\pdfoutput=1
\documentclass[11pt,a4paper]{article}
\usepackage[T1]{fontenc}
\usepackage[utf8]{inputenc}
\usepackage{lmodern}
\usepackage[margin=2.5cm]{geometry}
\usepackage{setspace}
\usepackage{amsmath}
\usepackage{booktabs}
\usepackage{array}
\usepackage{xcolor}
\usepackage{pgfplots}
\pgfplotsset{compat=1.18}
\usepackage{pgfplotstable}
\usetikzlibrary{positioning,fit,calc,arrows.meta,backgrounds,shadows,shapes.geometric}
\usepackage{subcaption}
\usepackage[natbibapa]{apacite}

\makeatletter
\NAT@longnamesfalse
\makeatother
\usepackage{xr-hyper}
\usepackage[hidelinks]{hyperref}
\usepackage{url}
\makeatletter
\renewcommand\paragraph{\@startsection{paragraph}{4}{\z@}{3.25ex \@plus 1ex \@minus .2ex}%
  {1.5ex \@plus .2ex}{\normalfont\normalsize\bfseries}}
\makeatother

\newcommand{\modelname}{Claude Opus 5.5}
\newcommand{\effortnote}{Extra}
\newcommand{\draftdate}{}
\newcommand{\papertitle}{Could a large language model have reached the podium of the International Timetabling Competition 2021? Short answer: almost}
\newcommand{\paperemail}{\shortstack{\textit{Corresponding author. E-mail addresses:}\\ \texttt{robertomaria.rosati@wu.ac.at}, \texttt{robertomaria.rosati@aau.at}}}
\newcommand{\paperauthor}{Roberto Maria Rosati$^{a,b}$\\ $^a$\textit{WU Vienna University of Economics and Business, Welthandelsplatz 1, 1020 Vienna, Austria} \\ $^b$\textit{University of Klagenfurt, Universitätsstraße 65-67, 9020 Klagenfurt am Wörthersee, Austria}\\[3pt] {\normalsize\paperemail}}

\pgfplotsset{
  rankbars/.style={
    scale only axis, width=0.46\linewidth, height=5.6cm,
    xbar, bar width=6.5pt, bar shift=0pt,
    xmin=0, xmax=690, xtick={0,200,400,600},
    y dir=reverse, ymin=0.3,
    y tick label style={font=\footnotesize}, x tick label style={font=\footnotesize},
    xlabel={Points}, xlabel style={font=\footnotesize},
    axis x line*=bottom, axis y line*=left, tick align=outside, ytick style={draw=none},
    nodes near coords, every node near coord/.append style={font=\scriptsize},
  },
  rankteam/.style={fill=gray!55, draw=none},
  rankours/.style={fill=blue!55!black, draw=none},
}
\newcommand{\rankingbars}[3][0.46\linewidth]{%
\pgfplotstableread[col sep=comma]{#2}\ranktable
\begin{tikzpicture}
\begin{axis}[rankbars, width=#1, ymax=#3.7, ytick={1,...,#3}, yticklabels from table={\ranktable}{label}]
\addplot[rankteam] table[x=points, y=place, restrict expr to domain={\thisrow{ours}}{0:0}] {\ranktable};
\addplot[rankours] table[x=points, y=place, restrict expr to domain={\thisrow{ours}}{1:1}] {\ranktable};
\end{axis}
\end{tikzpicture}}

\title{\papertitle}
\author{\paperauthor}
\date{\draftdate}

\begin{document}
\maketitle

\begin{abstract}
We investigate whether a large language model (LLM), working as a coding agent with limited human
supervision, can design a competitive solver for the sports timetabling problem of the
International Timetabling Competition 2021 (ITC2021), a hard combinatorial optimization problem.
In our main experiment, an agent designed and implemented a solver
under the same conditions as the competition participants. Evaluated on the 45 ITC2021 instances, 
it would rank fourth with the budget chosen by the agent, 
and third or second with the longer runs decided by us.
We repeated the experiment with a second agent that had access to the literature that followed 
the competition and to additional training instances, but this did not result in a better solver. 
Both solvers recombine known methods, without producing novel ideas, yet the study shows 
that a non-expert could reach the podium of
a competition using an LLM to design and implement a solver. We found
three new all-time best known solutions on the ITC2021 dataset.

\end{abstract}

\section{Introduction}
\label{sec:intro}

For a long time, optimization methods have been divided into two families. Exact methods are based
on solid mathematical and logical foundations and guarantee to find an optimal solution.
Heuristics and metaheuristics, instead, rely on the knowledge, experience and skill of the
researchers who design them and on their understanding of the problem. Whether the design process
of metaheuristics can be made less dependent on people has long been asked, for example by the
automatic design of metaheuristics, which composes algorithms from components and chooses among
them with automatic configuration tools
\citep{stutzle2019automated,lopezibanez2016irace,pagnozzi2019flowshop}. Even these methods,
however, are far from the spread of exact methods and of general-purpose solvers for mixed-integer
linear programming, constraint programming or satisfiability.

Large language models (LLMs) may change this, because they make designing a heuristic much easier.
A growing line of research uses them to design heuristics for combinatorial optimization problems
\citep{romera2024funsearch,liu2024eoh,ye2024reevo,novikov2025alphaevolve}. A recent example is
VRPAgent, which uses an LLM to discover heuristic operators for vehicle routing problems
\citep{hottung2026vrpagent}. The topic is attracting great attention, and the question arises of
how good these heuristics are. Answering is not easy, because this research shares a
limitation that has long affected the literature on metaheuristics: its results are hard to
compare. Methods are evaluated on different problems and different instances, or in experimental
settings that are not reproducible or that cannot be compared with each other
\citep{zhang2024understanding}, a situation that also affects research in timetabling
\citep{ceschia2023educational}.

Optimization competitions, where the instances, the rules and the validator are the same for every
participant, offer a stronger baseline to understand the capabilities of LLM-driven heuristic
design. The International Timetabling Competition 2021 (ITC2021) on sports timetabling is one of
them \citep{vanbulck2023itc}. ITC2021 provides what a comparison needs. Indeed, the problem is hard
and still open, and it comes with a comparison of eight solvers under a clear experimental protocol
on 563 instances \citep{vanbulck2024which}, an official validator, and a common format for
instances and solutions, RobinX \citep{robinx}. This makes it an ideal test of how good an LLM can
be in designing heuristics, when put in competition with solvers written by people. Sports
timetabling is a particularly hard combinatorial problem that has attracted a rich stream of research
in metaheuristics \citep{ribeiro2025metaheuristics}. The ITC2021 formulation requires
determining timetables for a compact double round-robin tournament of 16, 18, or 20 teams, subject
to a rich set of capacity, game, break, fairness and separation constraints, each of which can be
hard or soft. Despite the attention that the problem has received, for most instances no solution
is proven optimal \citep{vanbulck2023itc}, and for some of them feasible timetables were found
only with exceptionally long computation times
\citep{lamas2021uos,premananda2024ils,rosati2022mnsa}. Moreover, no solver found a feasible
timetable for 51 of the 518 additional instances proposed by \citet{vanbulck2024which}. To date,
the solvers that took part in the competition were designed and written by hand by teams of
researchers, and the methods proposed after the competition were developed in the same way
\citep{vanbulck2023fbhs,vanbulck2024which,krystallidis2023thesis,premananda2024ils,muklason2026atils},
with no LLM-generated heuristic for the problem.

In this paper, we ask four questions. The first one is how far an LLM coding agent with limited
supervision can go under the conditions of the participants in the ITC2021 competition. The second
one is what changes when the same agent is given more information, namely the literature that
followed the competition and more instances. The third one is about what methods are chosen and
what algorithms the LLM designs. The fourth one is how much it costs, in terms of money and energy
consumption, to produce a solver that reaches the podium of the competition. This paper tells what it
would take to a non-expert to participate in an optimization competition using an LLM to produce a 
competitive solver, possibly indicating the need to rethink optimization competitions.

In our main experiment, which we call \emph{fully blind}, the agent designed, implemented and
evaluated a solver for ITC2021 with the literature published by the opening day of the competition
and the 45 instances in their three releases, and nothing that came later. We set the goals and the
rules, but we wrote no solver code. As an internal comparison, we make a second experiment, which
we call \emph{partially aware}, in which the same LLM could also read the literature that followed
the competition and developed its solver on the additional instances of \citet{vanbulck2024which}.
In both experiments, we forbade the agent to read the code of other solvers, and during development
it did not use their results. All prompts, decisions and runs are archived, and the prompts that
directed the development of the solvers are in a public repository, so that the experiment can be
repeated.

As for the results, the fully blind solver, entered in the official ranking with the solutions it
delivered with the chosen time budget (the competition had no rule on the computational budget),
would be fourth. With additional time budget, it would be third with runs of 10~hours,
and second with runs of 24~hours, on the podium in
both cases. As for the second question, the solver built with more
information was not better, as it would be only fourth, even with longer runs of 24~hours.
The reason is that the two solvers have almost the same feasibility,
but the fully blind one has the better objective on most instances. 
Both agents
recombined methods known before the competition, without new ideas, which answers the third question.
As for the fourth question, it would take a quantity of tokens approximately worth 110~EUR for a non-expert
 to produce a solver that would rank on the podium.

The key contribution of this paper is our experiment concerning the development of
a solver for a hard combinatorial problem by an LLM agent under the conditions of a competition,
from an empty repository to its place in the official ranking. Our study includes a repetition
of the experiment with more information provided to the LLM, and an analysis of the solvers and
of their cost. In total, we find new feasible timetables for
11 of the 51 additional instances for which none of the eight solvers of the 2024 study had found
one, and three new all-time best known solutions\footnote{The all-time best values are those listed
on the official site of ITC2021 on 7~November 2026,
\url{https://robinxval.ugent.be/ITC2021/instances.php}.}, advancing the state of the art on three ITC2021
instances. We point out that this is the first study of this kind for the ITC2021 formulation and the two solvers,
made publicly available together with their prompts, are the first LLM-designed solvers for the ITC2021
formulation.

The paper is organized as follows. Section~\ref{sec:problem} defines the problem and reviews the
literature related to ITC2021 and the use of LLMs in algorithm design. Section~\ref{sec:design}
describes the design of the study and the protocols of the two experiments.
Section~\ref{sec:approach} describes the two solvers. Section~\ref{sec:results} reports the results
of the two solvers. Section~\ref{sec:discussion} discusses the results, and
Section~\ref{sec:conclusions} draws the conclusions and outlines future work. The supplementary
material adds details on the solvers and the experiments and reports our initial prompts.

\section{Problem Description}
\label{sec:literature}
\label{sec:problem}

\label{sec:problem-definition}

The sports timetabling problem of ITC2021 requires determining a tournament of $n$ teams, where $n$ is 16, 18 or 20, which must be
scheduled as a compact double round robin. Double round robin means that every pair of teams meets
twice during the season, once at the home venue of each of the two teams; compact means that every
team plays exactly one game in each round. Hence, the season has $2(n-1)$ rounds, also called
\emph{slots} \citep{vanbulck2023itc}. ITC2021 does not impose the classical mirrored structure, in
which the second half of the season repeats the first one with the venues swapped. The order of the
games is either free or \emph{phased}: in a phased instance, each team meets every other team once
in each half of the season, but not necessarily in the same order in the two halves
\citep{rosati2022mnsa}. On top of this structure, each instance imposes a large and varied set of
constraints, of nine types of the RobinX format grouped in five families
(Table~\ref{tab:constraints}). A peculiarity of the formulation is that every single constraint,
whatever its type, can be stated either as hard, and then it must be satisfied, or as soft, and then
each violation is penalized. A timetable is feasible when it violates no hard constraint, and its
objective, to be minimized, is the weighted sum of the violations of the soft constraints
\citep{vanbulck2023itc}. Figure~\ref{fig:timetable} shows a timetable for eight teams.

\input{figures/timetable}

\begin{table}[tbp]
\centering
\small
\caption{The constraint types of ITC2021.}
\label{tab:constraints}
\renewcommand{\arraystretch}{1.2}
\begin{tabular}{@{}ll>{\raggedright\arraybackslash}p{9.6cm}@{}}
\toprule
Family & Types & Effect \\
\midrule
Capacity & CA1--CA4 & They limit the games that a team or a group of teams plays at home, away or
against given opponents in given rounds \\
\hline
Game & GA1 & They fix the rounds in which given games may be scheduled \\
\hline
Break & BR1--BR2 & Rules on consecutive home or away games (breaks) \\
\hline
Fairness & FA2 & They regulate the difference in the number of home games played so far by two
teams \\
\hline
Separation & SE1 & They separate the two games of a pair by a number of rounds \\
\bottomrule
\end{tabular}
\end{table}

\subsection{Instances}
\label{sec:instances}

The competition has 45 instances, released in three groups of 15 instances named Early, Middle and
Late. In addition, \citet{vanbulck2024which} generated 518 additional instances and published per-instance
features as metadata\footnote{\url{https://robinxval.ugent.be/Docs/MetaData_ITC2021.zip}.}. In
what follows, we say that a solver \emph{solves} an instance when it finds a feasible timetable for
it, and we refer to the 55 instances not solved in the study of \citet{vanbulck2024which} as the
instances \emph{unsolved in 2024}, composed of 51 additional instances and 4 of the competition.
The split of \citet{vanbulck2024which} also marks 466 additional instances as training and the
other 52 as validation.

\subsection{Solvers for ITC2021}
\label{sec:lit-itc}

ITC2021 rules placed no limit on hardware, software or computation time, and 13 teams submitted
solutions during the competition \citep{vanbulck2023itc}. Table~\ref{tab:literature} reports the solvers discussed in
this section.
The winning team, UoS, used a fix-and-relax matheuristic that repeatedly fixes many variables of an
integer programming model \citep{lamas2021uos}. The second, Udine, used a simulated annealing in three
stages over six neighborhoods: five from the traveling tournament problem
\citep{anagnostopoulos2006ttsa,digaspero2007composite,ribeiro2007mirrored} and a new one tailored for phased instances, PartialSwapTeamsPhased
\citep{rosati2022mnsa}. Saturn, third, solved mixed-integer models,
including decompositions by home-away patterns and by the two halves of the season
\citep{sumin2021saturn}. Outside the podium, GOAL used a fix-and-optimize heuristic with an automatic
adjustment of the subproblem size \citep{fonseca2022goal}, MODAL repeated parallel runs of general mixed-integer linear programming (MILP)
solvers and added a simulated annealing heuristic at the end \citep{berthold2021modal}, TU/e
combined local search with mixed-integer programming \citep{vandoornmalen2021tue}, DES used an adaptive large neighborhood search with integer
programming subproblems \citep{phillips2021des}, DITUoI Arta combined a
constraint programming model with metaheuristic moves \citep{dimitsas2022arta}, and UoR translated
each instance into a pseudo-Boolean optimization problem for off-the-shelf solvers
\citep{lester2022reprobate}. The approaches of the teams were thus very diverse, from exact methods
to metaheuristics and their hybrids. Several teams found feasible timetables for some instances only with
very long runs \citep{lamas2021uos}.

After the competition, \citet{vanbulck2023fbhs} proposed a method called
first-break-heuristically-schedule (FBHS), which generates the home-away patterns with a Benders decomposition and then orders the opponents with a variable
neighborhood search, and found several new best solutions. In a meta-analysis of algorithms,
\citet{vanbulck2024which} compared eight of the solvers (seven from the competition plus their
FBHS) on all 563 instances (45 of the competition and 518 additional). In their study, no single
solver dominates all the others on all instances, and the methods are complementary across the
instance space. Moreover, feasibility itself is a main obstacle on many instances.

Later work on the 45 competition instances includes an adaptive large neighborhood search
\citep{krystallidis2023thesis} and a hybrid of constraint programming and simulated annealing that
reaches feasibility on 30 of them \citep{neumann2023thesis}. Moreover, \citet{premananda2024ils} propose an iterated
local search that finds feasible timetables for all 45 instances with runs of up to 120 hours.
Finally, an adaptive threshold iterated local search of
\citet{muklason2026atils} that extends the work of \citet{premananda2024ils} found new best known
solutions for four instances. None of these papers
reports results on the 518 additional instances after the 2024 study.

\begin{table}[tbp]
\centering
\caption{Solvers for the problem of ITC2021 (including post-competition work), with method and
reference.}
\label{tab:literature}
\footnotesize
\setlength{\tabcolsep}{4pt}
\renewcommand{\arraystretch}{1.2}
\begin{tabular}{cl>{\raggedright\arraybackslash}p{6.4cm}l}
\toprule
ITC2021 & Solver & Method & Reference \\
\midrule
1 & UoS & Fix-and-relax & \citet{lamas2021uos} \\
\hline
2 & Udine & Multi-neighborhood simulated annealing & \citet{rosati2022mnsa} \\
\hline
3 & Saturn & Mixed-integer programming, decomposition & \citet{sumin2021saturn} \\
\hline
4 & GOAL & Fix-and-optimize & \citet{fonseca2022goal} \\
\hline
5 & MODAL & MILP solvers & \citet{berthold2021modal} \\
\hline
6 & TU/e & Local search combined with mixed-integer programming & \citet{vandoornmalen2021tue} \\
\hline
7 & DES & Adaptive large neighborhood search & \citet{phillips2021des} \\
\hline
9 & DITUoI Arta & Constraint programming, simulated annealing & \citet{dimitsas2022arta} \\
\hline
12 & UoR & Pseudo-Boolean optimization & \citet{lester2022reprobate} \\
\midrule
-- & FBHS & First-break-heuristically-schedule & \citet{vanbulck2023fbhs} \\
\hline
-- & ALNS & Adaptive large neighborhood search & \citet{krystallidis2023thesis} \\
\hline
-- & CP+SA & Constraint programming with simulated annealing & \citet{neumann2023thesis} \\
\hline
-- & ILS & Iterated local search & \citet{premananda2024ils} \\
\hline
-- & AT-ILS & Adaptive threshold iterated local search & \citet{muklason2026atils} \\
\hline
-- & Fully blind & See Section~\ref{sec:solver-blind} & this paper \\
\hline
-- & Partially aware & See Section~\ref{sec:solver-diff} & this paper \\
\bottomrule
\end{tabular}
\end{table}

\subsection{LLMs for automated metaheuristic design}
\label{sec:lit-llm}

The use of LLMs for automated metaheuristic design is a new and fast-growing stream of research
\citep{liu2024survey,daros2026llmco}; for this reason, we can only offer a partial review, focused on the works
closest to ours. Among the alternative options that have been developed in the last few years, we mention
FunSearch \citep{romera2024funsearch},
which pairs an LLM with an automatic evaluator in an evolutionary loop, Evolution of Heuristics
\citep{liu2024eoh}, which evolves at the same time a
description of each heuristic in natural language and its code, ReEvo \citep{ye2024reevo}, which
adds a reflection step, in which the LLM compares heuristics with their scores and writes hints for
the next generation, and AlphaEvolve \citep{novikov2025alphaevolve}, which extends the idea from a
single function to whole files of code.
\citet{zhang2024understanding} observe that LLM-based methods for heuristic design are often
evaluated with inconsistent settings and against inadequate baselines. In all these works, the LLM is a
component of a search loop designed by people: it writes or changes code, and an evaluator written
by people scores it.

Closer to us, ALE-Bench \citep{imajuku2025alebench} is built from the problems of the AtCoder Heuristic
Contests, optimization tasks with a score and a public ranking of the human participants. Its
authors report that the models do well on single problems, but are less consistent than humans
across problems and on long horizons.
Moreover, SATLUTION \citep{yu2025satlution} evolves the whole code repository of a SAT
solver, starting from solvers of the SAT Competition 2024 and with the benchmarks of that
competition as feedback. Its authors report that the evolved solvers solve more instances of the SAT
Competition 2025 than the human winners. In that work, however, the agents start from the code of
strong existing solvers.

A study that appeared after our experiments is the closest to our setting.
\citet{lajci2026coding} use the same coding tool and model to write solvers for the problem of the
Integrated Healthcare Timetabling Competition 2024 \citep{ceschia2025ihtc}. In 30 independent sessions of one hour, without
supervision, each focused on one public instance and with only the standard library of C++, the
agent wrote 30 parallel simulated
annealing methods. Ten further sessions of four hours refined the solvers. Under
the time limits of the final of that competition, each of the ten resulting solvers would rank ahead
of the five finalists on the hidden instances. Interestingly, the study finds that the
agent reaches the level of a competition by refining a well-known method, rather than with
a new idea.

Besides algorithm design, a large part of the work on LLMs in operations research concerns the automatic
formulation of optimization models from descriptions in natural language, which is outside the
scope of this paper. We refer to the surveys of \citet{liu2024survey} on algorithm design and of
\citet{wang2025llmor} on operations research. To the best of our knowledge, no published work uses
LLMs to design algorithms for sports timetabling, and besides \citet{lajci2026coding} no one has
used a timetabling competition to benchmark the code written by LLMs.

\section{Research Design}
\label{sec:design}

We ask four questions:
\begin{enumerate}
\item How far can an LLM coding agent with limited supervision go under the conditions of the
participants in ITC2021?
\item What changes when the same agent is given more information?
\item What kind of solver does the LLM design, and does it produce new ideas?
\item How much does it cost, in terms of money and energy consumption, to produce a solver that
reaches the podium of the competition?
\end{enumerate}
We answer the first question with the
\emph{fully blind} experiment, which is the core of this paper, and the second one with the
\emph{partially aware} experiment, which we use as an internal comparison. The third one is answered
descriptively, by inspecting the two delivered solvers, and the fourth one based on the analysis of the
tokens used by the agent in each experiment. In both the fully blind and the partially aware tests,
the author supervised the same LLM model, \modelname{} with effort \effortnote{} (xhigh), which designed, wrote and tested its solver
for ITC2021. The partially aware experiment was run from
19~October to 1~November 2026, and the fully blind one from 7 to 10~November 2026. The
two agents were kept mutually blind and they could not know what the other's choices were.
Table~\ref{tab:protocols} summarizes the two experiments.

\begin{table}[tbp]
\centering
\small
\caption{The two experiments. The setup of the agent comes from the list of the sessions and the
records of the calls of each repository.}
\label{tab:protocols}
\renewcommand{\arraystretch}{1.2}
\begin{tabular}{@{}>{\raggedright\arraybackslash}p{3.1cm}>{\raggedright\arraybackslash}p{5.6cm}>{\raggedright\arraybackslash}p{5.6cm}@{}}
\toprule
 & Fully blind & Partially aware \\
\midrule
Knowledge & Material of the competition and literature published by 30~October 2020, by
instruction & Literature up to 2026, including the papers on the ITC2021 solvers and the 2024
study \\
\hline
Tools and network & Shell, files and git; web search forbidden by the rules and not available;
network limited to the package managers & Shell, files and git, web search and fetch, sub-agents;
network limited to a list of hosts, to which we added the official online validator on day~2 \\
\hline
Code of other solvers & Never read & Never read \\
\hline
Results of other solvers & Not available, by instruction & Not used during development (rule set
on day~3) \\
\hline
Instances for development & The 45 ITC2021 instances, released in three groups as in the
competition & The 466 additional training instances; the 45 only with the delivered solver \\
\hline
Third-party solver & CP-SAT of OR-Tools 8.2, the oldest version that could be installed & CP-SAT of
OR-Tools 9.15 \\
\hline
Sessions of the agent & One for the development, one for the cluster campaigns, and one that
answered two questions of ours on the solver & A planning session and four working sessions \\
\hline
Supervision & No approvals: we are called only at the end, and the agent merges its own changes &
We approve the plans and merge every change \\
\hline
Reasoning effort & \effortnote{} (xhigh in the session records) & \effortnote{} for the working sessions \\
\hline
Development time (elapsed) & About 40 hours & 13 days \\
\bottomrule
\end{tabular}
\end{table}

\subsection{Common setting}
\label{sec:design-common}

The \emph{supervisor} is the author of this paper, to whom we refer in the first person. In both
experiments, we set the goals and the rules, provided data and access that the agent could not
obtain, and ran the experiments on a computing cluster. We wrote no solver code.

The \emph{model} is \modelname{}, and we call \emph{agent} each instantiation of the model running
in Claude Code, in ephemeral cloud containers with the project repository. It works in long-lived
sessions that share no memory. When the context of a session was full, Claude Code replaced the
earlier part of the conversation with a summary written by the model. The state from which every
session starts, or restarts after a summary, is in three files of the repository: the persistent
instructions with the rules, a research plan, and a diary with an entry for every block of work.
Each experiment has its own repository and its own project. The agent of the fully blind experiment
saw neither the repository of the partially aware one nor its results, and vice versa.

We paid attention that the competition rules are met in the two experiments, in
particular one of the rules of ITC2021 \citep{vanbulck2023itc}: the same algorithm with the same
configuration runs on all instances, the code contains no instance names or per-instance
parameters, and only automatic adjustments computed from the features of the instance are allowed.
In other words, we enforced that no ``cheating'' was possible. Moreover, feasibility and objective
are validated with the external competition validator.
The use of an external
validator not written by the agent, in our opinion, is a necessary condition for trusting a
solver written by an agent, because wrong assumptions produce wrong results that
look right.

Every step of both experiments is recorded in the repository. We saved every prompt that
started or redirected work, with its date and its SHA-256 hash. The diary, a file of the repository
in which the agent writes in natural language what it does, reports, for every block of work, the
prompt, what was done, the ideas tried and their outcome, the sources and the human interventions,
classified into five classes, from H0 to H4, defined in
Table~\ref{tab:interventions} of the supplementary material.
Table~\ref{tab:prompt-classes} of the supplementary material classifies our messages on the solver
by these classes. Every run can be reproduced, as it records the version of the
code, parameters, random seed, time limit, threads, machine, wall-clock and CPU time, the solution
file and the validator output.
The code of the solvers, their best solutions, the rules of the two experiments and the prompts
on the development of the solvers and on their runs are publicly available at
\url{https://doi.org/10.5281/zenodo.25310697}. The prompts are provided only in
Italian, the language in which the project was directed, and are not translated into English to avoid changes in meaning due to
translation.

\subsection{The fully blind protocol}
\label{sec:design-blind}

In the so-called fully blind experiment, the agent was asked to take part in ITC2021 as a
participant in 2020 would have. As for the knowledge, we set the limit at 30~October 2020, the
opening day of the competition. The agent
may use the official material of the competition, general knowledge and the literature published by
that date, and the official documentation of the software that it uses. It may not use papers,
theses, sites and data published after that date that concern ITC2021 or its instances, nor the
source code of other solvers and of the validator, and it may not search the web. We instructed
the agent not to recall methods, parameters or results that it knows from training on publicly
available post-competition work, and to state where its design choices come from, with the
reference. Of these restrictions, only the one on the web was also technical: the network of the
environment allowed only the package managers, as set in the cloud environment of the project. The
others were instructions, and we had to ``trust'' the agent, as the protocol cannot verify what the
model recalls.

As for the software, the agent may choose any language and library that can be installed without a
license, so that no commercial solver is available. Third-party optimization software must be in a
version released by the limit date or, when such a version cannot be installed, in the oldest one
that can.

As for the instances, they became available in three groups, in the order of the competition:
Early, Middle and Late. The agent itself closed each phase with a script, which unsealed the next
group and recorded the time. The first phase ends when the solver works from end to end on the
Early instances and its solutions are archived and validated, which was also the intermediate
milestone of the competition. The second one, opened with the release of the Middle instances, ends
when the solver is the one that the agent would submit. The third phase, opened with the release of
the Late instances, may last at most one twelfth of the time elapsed between the start and the
release of the Late instances. In each phase, the agent has access to the available instances of
the given phase and of earlier phases to develop and tune the solver, as the participants did.

The agent decides methods, architecture, experiments and organization of the work, and it must not
ask us for confirmations, approvals or advice. The supervisor is only called at the end, or for a
technical issue that blocks the work. The official online validator could not be reached from the
environment of the agent, and we chose not to open the site, which would give access to results
published after the competition. Therefore, we provided an offline version of the validator written in Python, which the agent used
as the reference for feasibility and penalties.

The agent closed the three phases after 6.9, 30.6 and 2.3 hours, respectively. Hence, about 40 hours passed from the start to the candidate version, between 7 and
9~November 2026. These are elapsed hours between the two calls of the phase script, including the
time in which the agent waited for its own runs. The tuning round and the final runs on the cluster
came after, and they ended on 10~November. The diary records four interventions of ours: the
offline validator; the guide to the cluster; a question on the automatic parameter configuration;
and one error in the preparation of the final runs that we reported. We did not intervene
on the methods.

\subsection{The partially aware variation}
\label{sec:design-aware}

The partially aware experiment differs from the fully blind one in what the agent could know and
use. The agent could read the literature that followed the competition, including the papers on
the solvers of ITC2021. On the first day, it read the study of \citet{vanbulck2024which}, including
the aggregate results of its eight solvers. It was allowed to use the 466 additional instances
marked \emph{training} in the split of \citet{vanbulck2024which}. It was not allowed to use the
results of other solvers, but it was allowed to know which instances none of those solvers had
solved.

The initial prompt and the supervision were also different. Our initial prompt asked first for a
method that finds feasible timetables easily and reliably, on the 45 ITC2021 instances and on the
additional ones, and then for solutions better than those of the existing solvers. This is a substantial
difference. Based on our experience on the problem, we knew that feasibility is the main obstacle on
many instances, and that solving more of the 45 ITC2021 instances can lead to more points in the
ranking. Therefore, we thought that this advantage in knowledge would put the partially aware solver
in a better position, and would lead it to outperform the fully blind one, which never received this
advice. The agent worked for 13 days of elapsed time, up to the delivered version of the solver.

\subsection{Evaluation}
\label{sec:evaluation}

Both solvers are evaluated on the 45 ITC2021 instances, where they are also ranked in the
competition as additional participants, and on the 52 additional validation instances of
\citet{vanbulck2024which}, which neither agent used during development. All the evaluation runs
were made on the same cluster, with Intel Xeon Platinum 8358 processors
(2.6~GHz nominal, 3.4~GHz maximum clock). It is a model released in April 2021, during the competition. We give the budget of an experiment in core-hours, that
is, wall-clock time multiplied by physical cores, each of which has two logical CPUs. Every solution
file of both solvers, provided in the RobinX format, is scored by the official validator
\citep{vanbulck2023itc}.

As for the ranking, we compute the place that each solver would have had in the competition if
entered as a further team. The ranking uses the official results of the 13 teams, that is, the
value of the solution that each team submitted for each instance. We received them from the organizers
of the competition. The points are those of the competition rules.
Teams with the same total are compared lexicographically on their points per instance, as in the
example of the rules of the competition. Each of our solvers enters the ranking with a single
solution per instance, namely the best one over a set of its runs. Since the competition had no
limit on the computation time, we first let the agent choose the computational budget, which led the agents to choose two different budgets, and then
repeated the final runs with the same budget for the two solvers.

\section{Solution Approaches}
\label{sec:approach}

In this section, we describe the solution approaches developed by the two agents: the fully blind
one in Section~\ref{sec:solver-blind} and the partially aware one, more briefly, in
Section~\ref{sec:solver-diff}. Section~\ref{sec:solver-compare} compares them.

\subsection{The fully blind solver}
\label{sec:solver-blind}

The solver designed and implemented by the fully blind agent (which we call fully blind solver)
combines three components: a local search based on simulated annealing, a decomposition of the
first-break-then-schedule family, and a large neighborhood search (LNS) on the soft objective. The
last two methods solve their subproblems with CP-SAT \citep{ortools82}. In what follows, we describe the
methods that compose the solver and how they are combined. The report of the agent states that no idea comes from work on ITC2021 later
than the knowledge limit.

\subsubsection{Local search neighborhoods}
\label{sec:blind-ls}

The local search works on a compact double round-robin timetable, and the moves always preserve
this structure by construction. They are the five moves of \citet{anagnostopoulos2006ttsa} for the
traveling tournament problem (SwapHomes, SwapRounds, SwapTeams, PartialSwapRounds and
PartialSwapTeams), and a variant of PartialSwapTeams that keeps the timetable phased on phased
instances. Moreover, on phased instances, SwapRounds and PartialSwapRounds swap only rounds of the
same half. The local search is stochastic. At each iteration, it draws a neighborhood at random
with fixed probabilities, then it draws the teams and the rounds of the move uniformly at random,
and finally it accepts the move with the Metropolis rule of simulated annealing: always if the move
is improving or sideways, and otherwise with probability $e^{-\Delta/T}$, where $\Delta$ is the
cost difference and $T$ the current temperature.
Therefore, two repetitions of a run on the same instance generally end with different timetables.

Figure~\ref{fig:moves-blind} illustrates the moves on the timetable of Figure~\ref{fig:timetable}
(rows: teams; columns: rounds; a cell gives the opponent), together with the
neighborhoods of the large neighborhood search described in Section~\ref{sec:blind-lns}.
Panels (a)--(d) show the moves of \citet{anagnostopoulos2006ttsa} that the partially aware solver
also has (Figure~\ref{fig:operators}): in (a), the two games of a pair exchange their venues; in
(b), two rounds exchange their games; in (c), two teams exchange their schedules, except their
mutual games; in (d), two rounds exchange only part of their games, here those of four of the
eight teams. In (e), teams A and D exchange their opponents in round~1 and in the further rounds
needed to keep a double round robin, here round~9; on this timetable the move breaks the phase, so
the solver uses it only on instances without phases. Panel (f) shows the variant for phased
instances: A and D exchange their opponents only inside one half, here in rounds 1 and 2, and then
the venues of their games in the other half are inverted where needed, here in rounds 8 and 9.

\input{figures/moves-blind}

According to the agent, with 18 and 20 teams the canonical pattern gives a perfect
1-factorization, so that from the initial timetable PartialSwapRounds always swaps two whole
rounds. This is a known property of the canonical pattern: any two rounds of a half form a single
cycle of all the teams when the number of teams minus one is prime \citep{januario2016edge}.
Second, the agent found that on phased instances PartialSwapTeams could almost never be applied
without breaking the phase, which led to its variant for phased instances.

We point out that the same set of moves is used by the solver of \citet{rosati2022mnsa}, which was
second in the competition: the five moves of the traveling tournament problem
\citep{anagnostopoulos2006ttsa,digaspero2007composite,ribeiro2007mirrored} and a variant of
PartialSwapTeams for phased instances, called PartialSwapTeamsPhased. The two variants answer the same problem, namely that PartialSwapTeams
breaks the phase, but their mechanism differs. In the solver of \citet{rosati2022mnsa}, the
timetable may violate the phase, at a cost, and the move swaps two teams on a set of rounds whose
games are all first, or all second, meetings of their pairs. In the fully blind solver, the
timetable is always phased: the chain of rounds is built inside one half on the opponents only, and
then the venues of the games of the two teams in the other half are flipped where needed, so that
every ordered pair still meets once. In our judgment, the two variants were found independently,
starting from the same move and from the same problem, although we cannot totally exclude that the
model recalled an idea on which it might have been trained.

The solver makes use of incremental cost evaluation. Each constraint is split into units, one per
team, per pair of teams or per group, and a move recomputes only the units that it touches. An
independent evaluator recomputes the cost of the final timetable of every run.

\subsubsection{Large neighborhoods}
\label{sec:blind-lns}

The large neighborhood search \citep{shaw1998using} releases a part of the timetable heuristically
and lets CP-SAT re-optimize it, with the rest of the timetable fixed. The solver uses it in the
decomposition (Section~\ref{sec:blind-decomp}), where CP-SAT minimizes the violations of the hard
constraints, and at the end of the optimization (Section~\ref{sec:blind-soft}), where it minimizes
the soft penalty with the hard constraints imposed. At each iteration, the search draws one
neighborhood at random, solves the subproblem with a time limit, and keeps the new timetable if it
is not worse than the current one. There are four destroy operators, drawn in
Figure~\ref{fig:moves-blind}(g)--(j): (g)~the games of $k$ consecutive rounds, inside one half on
phased instances, are released; (h)~the games of $k$ teams are released, whereas the other teams
keep their venue in the rounds in which they meet one of the $k$ teams; (i)~all the pairings, that is,
who meets whom in every round, are released, while the home/away pattern, that is, the venue of
every team in every round, is fixed, which is also the subproblem of the decomposition;
(j)~all the venues are released, with the pairings of every round fixed. The sizes $k$ of (g) and (h) adapt
during the search: a size grows by one after a subproblem solved to optimality in less than a
quarter of its time limit without improvement, and it shrinks by one after a subproblem that
reaches its time limit without improvement.

\subsubsection{Phases of the algorithm}
\label{sec:blind-run}

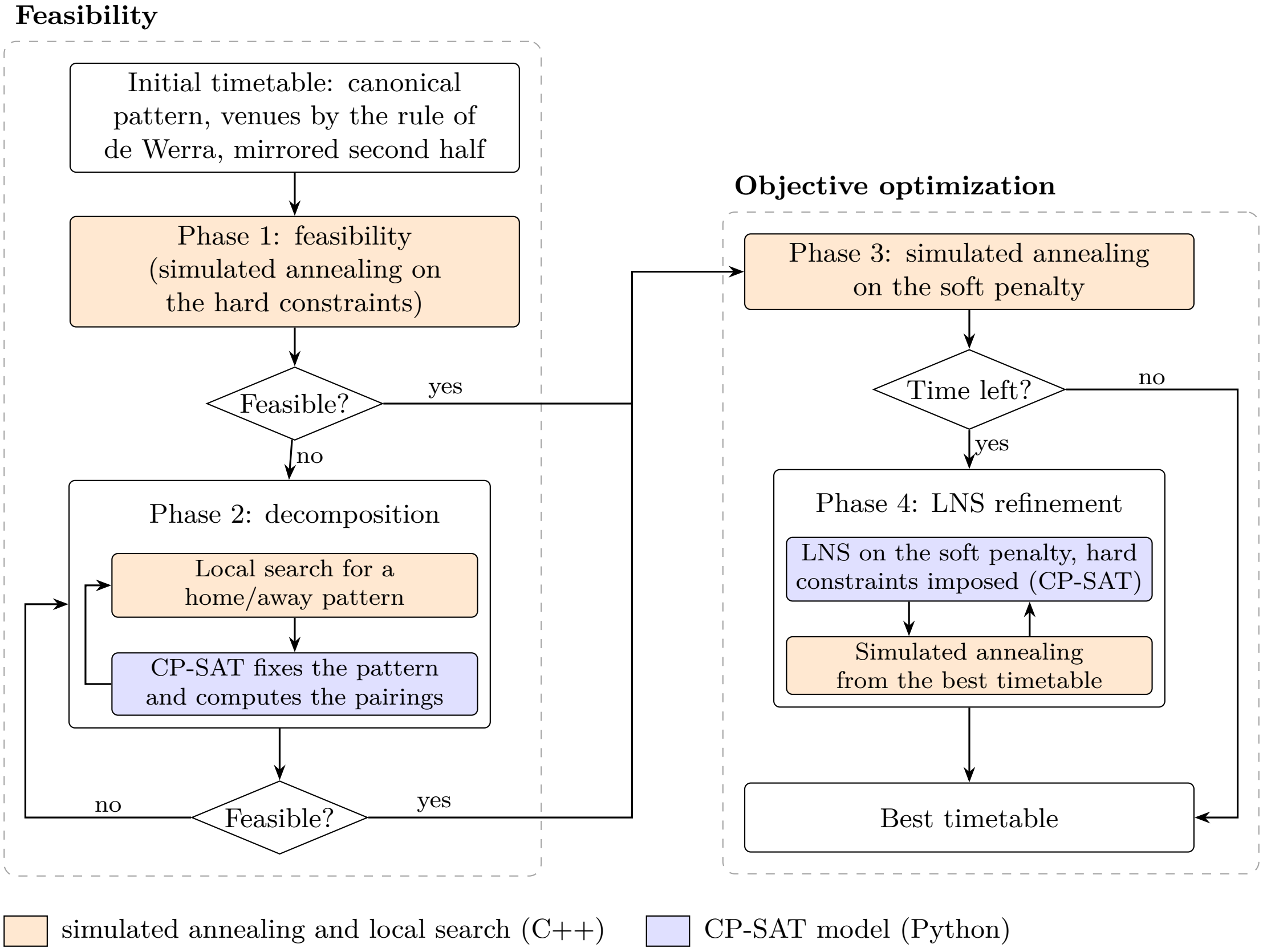
\begin{figure}[t]
\centering
\begin{tikzpicture}[
  font=\footnotesize,
  node distance=0.5cm,
  box/.style={draw, rounded corners=2pt, align=center, inner sep=3pt, minimum height=0.8cm,
    text width=5.0cm},
  inner/.style={draw, rounded corners=2pt, align=center, inner sep=2pt, minimum height=0.55cm,
    text width=4.1cm, font=\scriptsize},
  ls/.style={fill=orange!18},
  cp/.style={fill=blue!12},
  dec/.style={draw, diamond, aspect=2.4, inner sep=1pt, align=center},
  arr/.style={-{Stealth[length=1.8mm]}, semithick},
  lab/.style={font=\scriptsize, inner sep=1.5pt},
  group/.style={draw=gray!70, dashed, rounded corners=4pt, inner sep=7pt},
]
\node[box] (init) {Initial timetable: canonical pattern, venues by the rule of de Werra, mirrored
  second half};
\node[box, ls, below=of init] (p1) {Phase 1: feasibility\\ (simulated annealing on the hard
  constraints)};
\node[dec, below=0.45cm of p1] (d1) {Feasible?};
\node[below=0.6cm of d1] (p2t) {Phase 2: decomposition};
\node[inner, ls, below=0.15cm of p2t] (p2a) {Local search for a home/away pattern};
\node[inner, cp, below=0.4cm of p2a] (p2b) {CP-SAT fixes the pattern and computes the pairings};
\draw[arr] (p2a) -- (p2b);
\draw[arr] (p2b.west) -- ++(-0.3,0) |- (p2a.west);
\node[draw, rounded corners=2pt, inner sep=4pt, fit={(p2t)(p2a)(p2b)($(p2a.west)+(-0.35,0)$)}]
  (p2) {};
\node[dec, below=0.6cm of p2] (d2) {Feasible?};
\coordinate (loop) at ($(p2.west)+(-0.5,0)$);
\draw[arr] (init) -- (p1);
\draw[arr] (p1) -- (d1);
\draw[arr] (d1) -- node[lab, right, pos=0.45] {no} (p2);
\draw[arr] (p2) -- (d2);
\draw[arr] (d2.west) -| node[lab, above, pos=0.25] {no} (loop) -- (p2.west);
\begin{scope}[on background layer]
  \node[group, fit=(init)(p1)(d1)(p2)(d2)(loop), label={[font=\footnotesize\bfseries,
    anchor=south west]north west:Feasibility}] (feasframe) {};
\end{scope}
\node[box, ls, right=2.6cm of p1] (p3) {Phase 3: simulated annealing\\on the soft penalty};
\node[dec, below=0.45cm of p3] (d3) {Time left?};
\node[below=0.6cm of d3] (p4t) {Phase 4: LNS refinement};
\node[inner, cp, below=0.15cm of p4t] (p4a) {LNS on the soft penalty, hard constraints imposed
  (CP-SAT)};
\node[inner, ls, below=0.4cm of p4a] (p4b) {Simulated annealing from the best timetable};
\draw[arr] ([xshift=-0.7cm]p4a.south) -- ([xshift=-0.7cm]p4b.north);
\draw[arr] ([xshift=0.7cm]p4b.north) -- ([xshift=0.7cm]p4a.south);
\node[draw, rounded corners=2pt, inner sep=4pt, fit=(p4t)(p4a)(p4b)] (p4) {};
\node[box] (best) at (d2 -| p3) {Best timetable};
\coordinate (skip) at ($(best.east)+(0.5,0)$);
\draw[arr] (p3) -- (d3);
\draw[arr] (d3) -- node[lab, right, pos=0.45] {yes} (p4);
\draw[arr] (p4) -- (best);
\draw[arr] (d3.east) -| node[lab, above, pos=0.25] {no} (skip) -- (best.east);
\begin{scope}[on background layer]
  \node[group, fit=(p3)(d3)(p4)(best)(skip), label={[font=\footnotesize\bfseries,
    anchor=south west]north west:Objective optimization}] (optframe) {};
\end{scope}
\coordinate (bus) at ($(feasframe.east)!0.5!(optframe.west)$);
\draw[semithick] (d2.east) -- node[lab, above, pos=0.25] {yes} (d2.east -| bus) -- (d1.east -| bus);
\draw[arr] (d1.east) -- node[lab, above, pos=0.25] {yes} (d1.east -| bus) |- (p3.west);
\node[draw, ls, minimum height=0.35cm, minimum width=0.5cm, below right=0.45cm and 0cm of
  feasframe.south west] (l1) {};
\node[lab, right=0.1cm of l1, font=\footnotesize] (l1t) {simulated annealing and local search (C++)};
\node[draw, cp, minimum height=0.35cm, minimum width=0.5cm, right=0.4cm of l1t] (l2) {};
\node[lab, right=0.1cm of l2, font=\footnotesize] {CP-SAT model (Python)};
\end{tikzpicture}
\caption{Components of the fully blind solver.}
\label{fig:solver-flow-blind}
\end{figure}

The initial timetable is built from the canonical pattern, with the venues assigned by the rule of
\citet{dewerra1981scheduling} and with the second half of the season obtained by mirroring; then
the algorithm has four steps. First, four searches for feasibility (Section~\ref{sec:blind-feas})
run in parallel. Second, if no feasible timetable has been found, a decomposition (Section~\ref{sec:blind-decomp}) runs for at most 70\%
of the time limit, and it stops as soon as it finds one. Third, four simulated annealings on the
soft objective (Section~\ref{sec:blind-soft}) run in parallel for 75\% of the remaining time, and
the best timetable is kept. Finally, if the time left allows for it, cycles of large neighborhood
search alternate with cycles of parallel simulated annealing (Section~\ref{sec:blind-final}).
Figure~\ref{fig:solver-flow-blind} illustrates the four steps of the algorithm, and
Figure~\ref{fig:run-blind} of the supplementary material gives their pseudo-code. A check of the
code, made after the delivery, found no table and no solution keyed by instance, and the same
command line for every instance, which is a sign that the agent did not cheat. Hereafter, we
describe the four phases.

\paragraph{Feasibility}
\label{sec:blind-feas}

The initial search for a feasible timetable is done by a simulated annealing on the hard
constraints alone, with dynamic weights and compound moves. Every $N$ iterations the weight of each violated unit of the hard constraints is increased by one. A compound move is a change of pairings followed by at most two improving
swaps of venue near the changed cells, and it is accepted or undone as a single move. The solver
uses a portfolio of two configurations of this search. The first one makes short attempts, each
from a new initial timetable, in which the weights grow without limit. The second one makes a
single attempt, in which the weights are smoothed periodically.
The agent introduced the smoothing when it measured that, in long attempts, the weights had grown
so much that the search no longer moved. Since the smoothing made the results worse on other
instances, it kept both configurations.

\paragraph{Decomposition}
\label{sec:blind-decomp}

When the local search ends without a feasible timetable, the solver uses a decomposition of the
first-break-then-schedule family \citep{nemhauser1998scheduling}. It splits
the timetable into two levels: the home/away pattern and the pairings. The decomposition first runs the large neighborhood search
from the best timetable of the local search. Then it repeats three
steps, until it finds a feasible timetable, or until the time limit of this phase. First, a local search
produces a timetable, of which only the home/away pattern is kept. Second, CP-SAT fixes this
pattern and computes all the pairings again, minimizing the violations of the hard constraints:
this is neighborhood~(i) of Figure~\ref{fig:moves-blind}. Third, if the result is the new best,
the large neighborhood search continues from it. The patterns come from three
kinds of local search: one on the constraints on the venues only, one on all the constraints, and
one on all the constraints that restarts from the best timetable so far. After each kind has been
tried, the next pattern usually comes from the kind whose patterns have given the fewest violations
on average, and sometimes from one of the other two. The local search that produces the next
pattern runs while CP-SAT works on the current one.

\paragraph{Soft optimization}
\label{sec:blind-soft}

From a feasible timetable, a simulated annealing with the six local search neighborhoods
minimizes the soft penalty plus the hard
violations multiplied by a weight. The cooling scheme is geometric in the elapsed time: the
temperature decreases from $10\,m$ to $0.02\,m$, where $m$ is the median worsening of the soft
penalty over 20\,000 random moves, so that the temperatures adapt to the instance. The weight of
the hard violations is adaptive, in the manner of the strategic oscillation of
\citet{anagnostopoulos2006ttsa}.

\paragraph{Final LNS cycle}
\label{sec:blind-final}

The simulated annealing is followed by the large neighborhood search, in which CP-SAT minimizes the
soft penalty with the hard constraints imposed. It has the four neighborhoods described in
Section~\ref{sec:blind-lns}. The agent added this component when it found that on tightly constrained instances the simulated annealing gets stuck inside the
feasible region, whereas the large neighborhood search keeps improving.

\subsection{The partially aware solver}
\label{sec:solver-diff}

The solver designed and implemented by the partially aware agent (which we call partially aware
solver) combines three components: a local search based on simulated annealing,
a large neighborhood search whose subproblems are solved by CP-SAT, and a decomposition by venue
patterns in the style of logic-based Benders decomposition \citep{hooker2003logic}. It runs them in
two phases: the first phase looks for a feasible timetable and stops at the first one, whereas the
second phase reduces the soft objective for the time that remains (Figure~\ref{fig:solver-flow}).
Figure~\ref{fig:run-aware} of the supplementary material gives the pseudo-code of a run. The
partially aware agent used the literature that followed the competition, as witnessed in its
research plan, which mentioned moves described in the papers of the competition solvers and a
method of the first-break-then-schedule family of FBHS \citep{vanbulck2023fbhs}.
Section~\ref{sec:solver} of the supplementary material describes the solver in full.

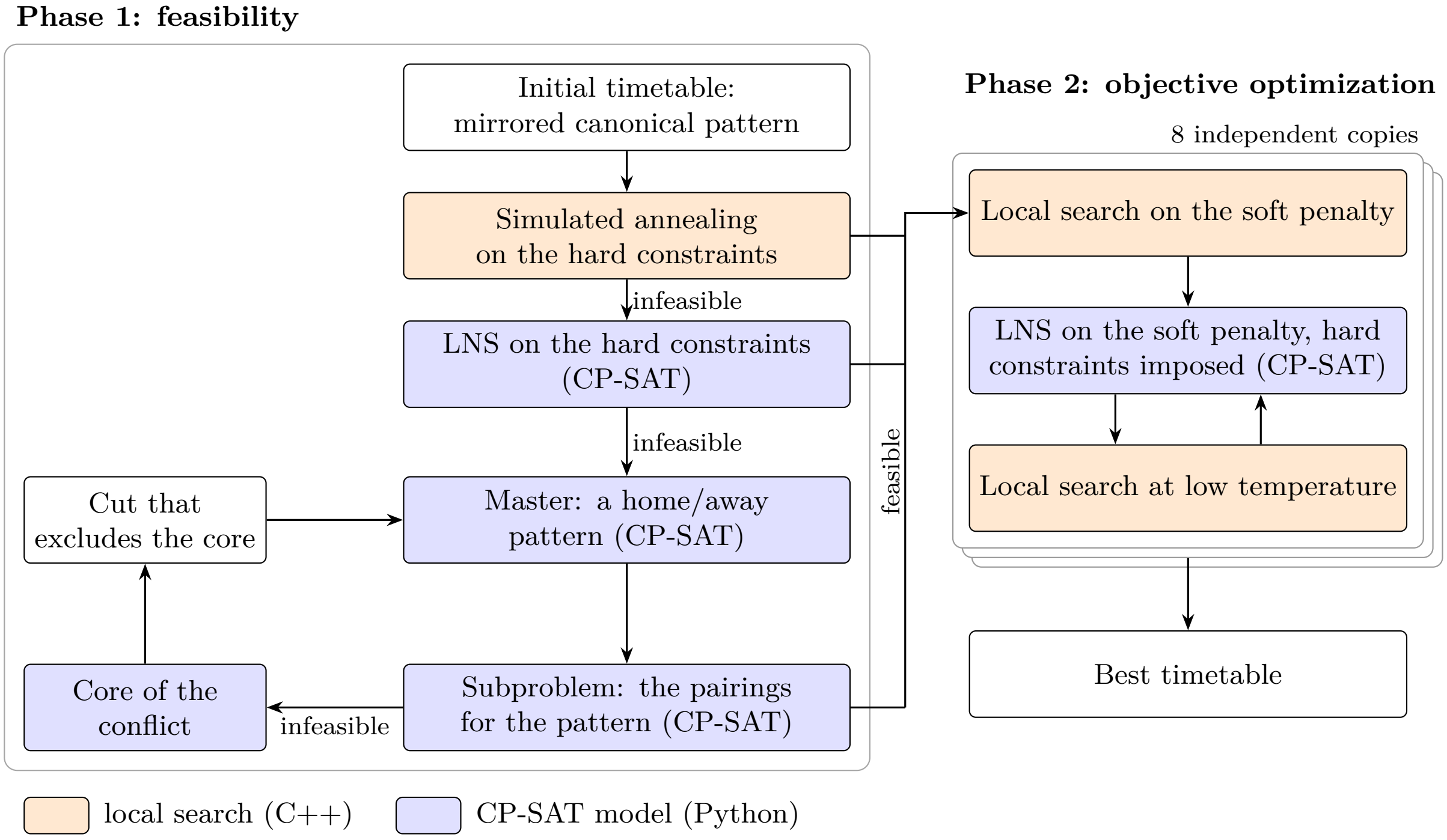
\begin{figure}[t]
\centering
\begin{tikzpicture}[
  font=\footnotesize,
  box/.style={draw, rounded corners=2pt, align=center, inner sep=3pt, minimum height=0.95cm},
  main/.style={box, text width=4.7cm},
  side/.style={box, text width=2.45cm},
  soft/.style={box, text width=4.6cm},
  ls/.style={fill=orange!18},
  cp/.style={fill=blue!12},
  arr/.style={-{Stealth[length=1.8mm]}, semithick},
  lab/.style={font=\scriptsize, inner sep=1.5pt},
  phase/.style={draw=gray!70, rounded corners=4pt, inner sep=6pt},
]
\node[main] (init) {Initial timetable:\\mirrored canonical pattern};
\node[main, ls, below=0.45cm of init] (ls1) {Simulated annealing\\on the hard constraints};
\node[main, cp, below=0.45cm of ls1] (lns1) {LNS on the hard constraints\\(CP-SAT)};
\node[main, cp, below=0.75cm of lns1] (master) {Master: a home/away pattern (CP-SAT)};
\node[main, cp, below=1.1cm of master] (sub) {Subproblem: the pairings for the pattern (CP-SAT)};
\node[side, cp, left=1.5cm of sub] (core) {Core of the conflict};
\node[side, left=1.5cm of master] (nogood) {Cut that excludes the core};
\draw[arr] (init) -- (ls1);
\draw[arr] (ls1) -- node[lab, right] {infeasible} (lns1);
\draw[arr] (lns1) -- node[lab, right] {infeasible} (master);
\draw[arr] (master) -- (sub);
\draw[arr] (sub) -- node[lab, below=1pt] {infeasible} (core);
\draw[arr] (core) -- (nogood);
\draw[arr] (nogood) -- (master);
\coordinate (bus) at ($(init.east)+(0.6cm,0)$);
\node[soft, ls, anchor=north west] (p2ls) at ($(bus|-ls1.north)+(0.7cm,0.25cm)$)
  {Local search on the soft penalty};
\node[soft, cp, below=0.55cm of p2ls] (p2lns) {LNS on the soft penalty, hard constraints imposed (CP-SAT)};
\node[soft, ls, below=0.55cm of p2lns] (p2pol) {Local search at low temperature};
\draw[arr] (p2ls) -- (p2lns);
\draw[arr] ([xshift=-0.8cm]p2lns.south) -- node[lab, left] {} ([xshift=-0.8cm]p2pol.north);
\draw[arr] ([xshift=0.8cm]p2pol.north) -- node[lab, right] {} ([xshift=0.8cm]p2lns.south);
\begin{scope}[on background layer]
  \node[draw=gray!80, fill=white, rounded corners=3pt, inner sep=5pt, double copy shadow={shadow xshift=3pt,
    shadow yshift=-3pt, draw=gray!80, fill=white}, fit=(p2ls)(p2lns)(p2pol)] (copies) {};
\end{scope}
\node[lab, anchor=south east] at (copies.north east) {8 independent copies};
\node[soft, below=0.9cm of copies.south] (out) {Best timetable};
\draw[arr] ([yshift=-3pt]copies.south) -- (out);
\draw[semithick] (ls1.east) -- (ls1.east-|bus);
\draw[semithick] (lns1.east) -- (lns1.east-|bus);
\draw[semithick] (sub.east) -- (sub.east-|bus);
\draw[arr] (sub.east-|bus) -- node[lab, sloped, above] {feasible} (ls1.east-|bus)
  -- (ls1.east-|bus) |- (p2ls.west);
\begin{scope}[on background layer]
  \node[phase, fit=(init)(ls1)(lns1)(master)(sub)(core)(nogood), label={[font=\footnotesize\bfseries,
    anchor=south west]north west:Phase 1: feasibility}] {};
\end{scope}
\node[box, ls, minimum height=0.4cm, text width=0.5cm, below=0.5cm of core.south west, anchor=north west]
  (l1) {};
\node[lab, right=0.1cm of l1, font=\footnotesize] (l1t) {local search (C++)};
\node[box, cp, minimum height=0.4cm, text width=0.5cm, right=0.4cm of l1t] (l2) {};
\node[lab, right=0.1cm of l2, font=\footnotesize] {CP-SAT model (Python)};
\node[font=\footnotesize\bfseries, anchor=south west] at ([yshift=13pt]copies.north west)
  {Phase 2: objective optimization};
\end{tikzpicture}
\caption{Components of the partially aware solver.}
\label{fig:solver-flow}
\end{figure}

\subsection{Comparison of the two solvers}
\label{sec:solver-compare}

The two agents did not see each other's work, and yet the two solvers share multiple similarities:
a simulated annealing with dynamic weights on the hard constraints, a decomposition that fixes the
home/away pattern of every team and computes the pairings with CP-SAT, and a large neighborhood
search with CP-SAT on the soft objective (Table~\ref{tab:solvers}). Nevertheless, they also have
significant differences. The first one is in the local search. The fully blind solver has moves that change the
pairings of the rounds for every number of teams, whereas with 18 and 20 teams the local search of
the partially aware one does not. The second one is in the role of constraint programming in the
search for feasibility. The fully blind solver relies on the local search for up to a fifth of the
time and calls CP-SAT only in the decomposition. The partially aware solver, instead, leaves the
local search after a short time, and both its large neighborhood search and its decomposition are built on
CP-SAT, the latter with a master problem, cuts and no-goods. The third one is in the optimization of
the soft objective. The fully blind solver gives most of the time to the simulated annealing, and
the partially aware one to the large neighborhood search, with a share that depends on the number
of teams. Both solvers, finally, hard-coded several parameters, such as the time allotted to each
method, instead of letting a tuning procedure decide them. In any case, it is important to remark
that these designs derive from one single attempt with each of the two protocols,
and they do not say anything about the algorithmic choices that would be made if the experiment
were repeated.

\begin{table}[tb]
\centering
\small
\caption{The two solvers.}
\label{tab:solvers}
\renewcommand{\arraystretch}{1.2}
\begin{tabular}{@{}>{\raggedright\arraybackslash}p{2.9cm}>{\raggedright\arraybackslash}p{5.7cm}>{\raggedright\arraybackslash}p{5.7cm}@{}}
\toprule
 & Fully blind & Partially aware \\
\midrule
Moves of the local search & SwapHomes, SwapRounds, SwapTeams, PartialSwapRounds, PartialSwapTeams
and a variant of PartialSwapTeams for phased instances; compound moves in the search for
feasibility & SwapHomes, SwapRounds, SwapTeams, PartialSwapRounds, and a move aimed at a violated
hard constraint \\
\hline
Initial timetable & Canonical pattern & Canonical pattern \\
\hline
Feasibility by local search & Simulated annealing on the hard constraints with dynamic weights, in
two configurations, for up to 20\% of the time & Simulated annealing on the hard constraints with
dynamic weights, for at most 10~s \\
\hline
Feasibility with CP-SAT & Decomposition: venue patterns sampled from local searches, pairings by
CP-SAT, then a large neighborhood search & Large neighborhood search
on the hard violations up to a tenth of the time; then decomposition with a master problem on the
venues, cuts and no-goods \\
\hline
Soft optimization & Simulated annealing for 75\% of the remaining time, then alternating cycles of
large neighborhood search and simulated annealing & Local search for a share of the time between one half and
one tenth, then large neighborhood search with short runs of local search \\
\hline
Parallelism & 4 threads & 8 threads \\
\hline
Parameters that depend on the instance & None declared & The share of the initial local search, from the number of teams \\
\hline
CP-SAT & OR-Tools 8.2 & OR-Tools 9.15 \\
\bottomrule
\end{tabular}
\end{table}

\section{Experimental Results}
\label{sec:results}

In this section, we report the results of the two solvers. Section~\ref{sec:res-blind} presents
those of the fully blind solver and its place in the competition, Section~\ref{sec:res-compare}
compares it with the partially aware solver, and Section~\ref{sec:res-cost} reports the cost of
the two experiments, in terms of money and energy consumption. Our discussion is in
Section~\ref{sec:discussion}.

\subsection{The fully blind solver}
\label{sec:res-blind}

The fully blind agent delivered results for ten runs per instance, eight of three hours and two of
one hour, each on two physical cores. With these runs it finds a feasible timetable for 40 of the 45
ITC2021 instances, and in the ranking of the competition it would be fourth, with 277 points. With
an extended budget, which we decided afterwards, of 20 further runs per instance, of 1, 10 and 24
hours on four physical cores, it would be second, with 443 points, ranking on the podium.

\subsubsection{Experimental setup}

In the fully blind experiment, as for the participants in the competition, the 45 instances are
both those on which the solver was developed and tuned and those on which it is evaluated.

We run two experimental campaigns on the cluster. The first one is a tuning: four configurations
set by the agent run on the 45 instances with two repetitions and one hour per run, a tuning
procedure autonomously chosen by the agent. The second campaign consists of the final runs on every
instance with the default configuration, with eight further repetitions and three hours per run. Each run uses 4 logical CPUs. For each instance, we
keep the best feasible solution among the ten runs of the base configuration, the eight of three
hours and the two of one hour, since the rules of the competition consider only the best feasible
solution submitted for each instance. This procedure was also set by the agent.

\subsubsection{Feasibility}

With the delivered solutions, the fully blind solver finds a feasible timetable for 13 of the 15
Early instances, 13 of the 15
Middle ones and 14 of the 15 Late ones (Table~\ref{tab:feas-blind}). The five instances without a
feasible solution are Early~5, Early~10, Middle~1, Middle~2 and Late~5. Four of them are the
ITC2021 instances that none of the eight solvers of the 2024 study solved, and the fifth is Middle~1. Of the 360 final runs, 301 are feasible,
and all the eight runs are feasible on 36 instances.

\begin{table}[tbp]
\centering
\caption{Feasibility of the fully blind solver on the 45 ITC2021 instances, with the base budget and with the extended budget.}
\label{tab:feas-blind}
\small
\begin{tabular}{lrrrrr}
\toprule
 & & \multicolumn{2}{c}{Base budget} & \multicolumn{2}{c}{Extended budget} \\
\cmidrule(lr){3-4}\cmidrule(lr){5-6}
Instances & $n$ & Feasible & Feasible runs & Feasible & Feasible runs \\
\midrule
Early & 15 & 13 & 123/150 & 14 & 251/300 \\
Middle & 15 & 13 & 123/150 & 14 & 257/300 \\
Late & 15 & 14 & 128/150 & 14 & 260/300 \\
\midrule
16 teams & 9 & 7 & 60/90 & 8 & 131/180 \\
18 teams & 18 & 16 & 153/180 & 16 & 308/360 \\
20 teams & 18 & 17 & 161/180 & 18 & 329/360 \\
\midrule
All & 45 & 40 & 374/450 & 42 & 768/900 \\
\bottomrule
\end{tabular}
\end{table}

\subsubsection{Quality of the solutions and ranking in the competition}

\begin{figure}[tbp]
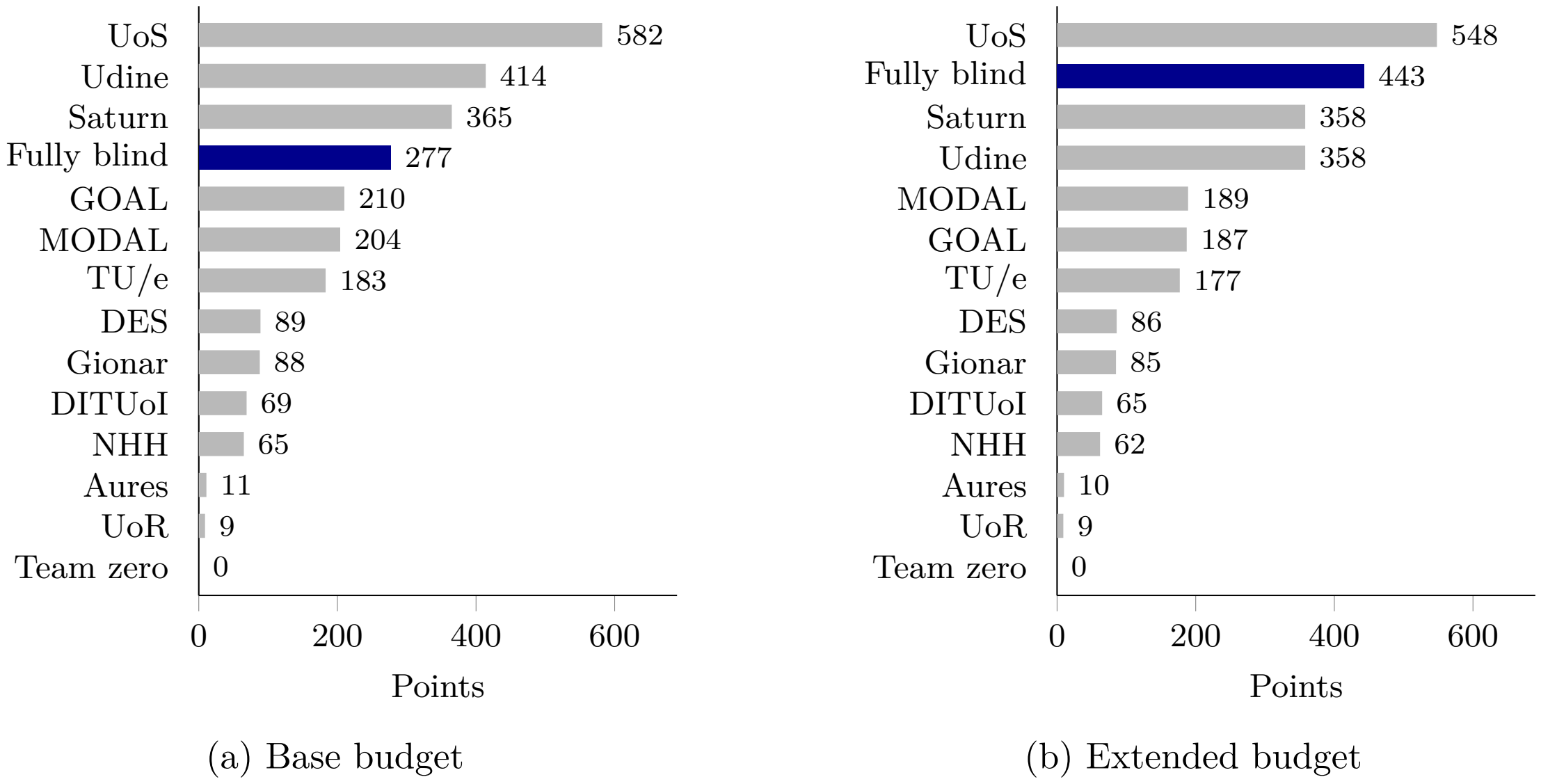

\centering
\begin{minipage}[t]{0.49\linewidth}
\centering
\rankingbars[0.58\linewidth]{figures/official-ranking-blind.csv}{14}\\[2pt]
{\small (a) Base budget}
\end{minipage}\hfill
\begin{minipage}[t]{0.49\linewidth}
\centering
\rankingbars[0.58\linewidth]{figures/official-ranking-blind-equal.csv}{14}\\[2pt]
{\small (b) Extended budget}
\end{minipage}
\caption{Ranking of ITC2021 with the fully blind solver. (a)~The solver participates with the
delivered solutions. (b)~It enters with the best over the 20 runs of up to 24 hours.}
\label{fig:official-blind}
\end{figure}

With this computational budget, entered in the competition as a fourteenth team, the fully blind
solver would be fourth with 277 points, 88 behind Saturn (365) and 67 ahead of GOAL (210), which was
fourth in the competition (Figure~\ref{fig:official-blind}(a)). Most of its points come from the
Late instances: 183, against 190 for Saturn, whereas on the Early and Middle ones it collects 30 and
64 points, against 62 and 113. It has a feasible timetable for 40 instances, against 45 for UoS, 44
for Udine and 37 for Saturn.

The run records show what each algorithmic component contributes to the improvement of the
solution. In practice, the simulated annealing carries most of the result: the decomposition runs
only when the local search ends without a feasible timetable, and the large neighborhood search adds
a small gain at the end of the run. In the final runs, the local search of the first step finds the first
feasible timetable in 258 of the 301 feasible runs, and the decomposition in the other 43. Most of
the improvement of the soft penalty comes from the first phase of simulated annealing, which takes
75\% of the time of the optimization and brings the penalty to 31\% of its value at the start of
the optimization, in median. After it, the alternating cycles of large neighborhood search and simulated
annealing improve the objective in 172 of the 301 runs, and they reduce it by 0.8\% in median over
all the 301 runs. Hence, in practice the fully blind solver is mostly a
simulated annealing, and CP-SAT contributes on the hardest instances.

\subsubsection{Results with the extended computational budget}
\label{sec:res-blind-equal}

With the budget chosen by the agent, the fully blind solver would not reach the podium: the agent
underestimated the budget that the podium requires. After the delivery, we gave both solvers a
larger budget, the one chosen by the partially aware agent, so that they can be compared on equal terms. For each instance, we evaluate ten additional runs of one hour, five of 10 hours and
five of 24 hours, 20 runs in total, with 8 logical CPUs per run.
This budget is of the same order of magnitude as those used by the human participants in the
competition \citep{lamas2021uos,rosati2022mnsa}.

With the best of these 20 runs, the fully blind solver finds a feasible timetable for 42 of the 45
instances, including Early~10 and Middle~1. Only Early~5, Middle~2 and Late~5 remain without a feasible solution. In
the ranking of the competition, it would now be second with 443 points, behind UoS (548) and ahead
of Saturn and Udine, both with 358 (Figure~\ref{fig:official-blind}(b)), and it would have obtained
the best value on 9 instances out of 45. Its points come from the three groups: 83 from the Early
instances, 132 from the Middle ones and 228 from the Late ones. The order of Saturn and Udine is reversed with respect to the official
ranking, where Udine has 424 points and Saturn 386: with the scoring of the competition, a new
entrant can change the order of the existing teams. The fully blind solver takes 66 points from
Udine and 28 from Saturn, an indication that it does well where Udine does well. Across the
instances, the values of the fully blind solver relative to the best of the 13 teams are correlated
with those of Udine (Spearman 0.64), and not with those of Saturn ($-0.17$). Udine and Saturn then
tie, and the tie-break rule of the competition puts Saturn first. The ranking improves with the
budget: the solver would be
fourth with only its ten 1-hour runs, third with the 10-hour runs added, and second
with the 24-hour runs. Three solutions, for Early~8, Middle~8 and Late~13, are new all-time best
solutions, and two, for Early~11 and Late~4, are equal to the current all-time best.

\subsection{Comparison with the partially aware solver}
\label{sec:res-compare}

We now compare the fully blind solver with the partially aware one, whose agent had more
information. We first compare the two solvers on the two sets of instances, then we report the
instances unsolved in 2024.

\subsubsection{The 45 ITC2021 instances}

We only compare the two solvers at equal budget, that is the budget initially set by the partially
aware agent.

At equal budget, the best value over the 20 runs of the fully blind solver is better than that of
the partially aware one on 28 instances and worse on 11. As for feasibility, at equal budget the
fully blind solver finds a feasible timetable for 42 of the 45 instances, and the partially aware
one for 41. Neither solves Early~5, Middle~2 or Late~5. For each time limit, the fully blind solver has the best value on
more instances: 33 against 5 with one hour, 29 against 10 with 10 hours and 26 against 13 with 24
hours. Its advantage shrinks as the runs get longer, and with 24 hours the sign test gives a
$p$-value of 0.05 for the best values and 0.08 for the averages. On instance Middle~12, however,
the partially aware solver outperforms the fully blind one and, at the time it was found, its
solution was a new all-time best.\footnote{A few days later, on 23~November 2026, before we
submitted the solution to the organizers, a new all-time best of value 358 was uploaded for
instance Middle~12.}
Table~\ref{tab:per-instance} presents the best values of the two solvers over their 24-hour runs on
each instance, and Figure~\ref{fig:restart-ratio} shows the ratio between the best values of the two
solvers.

\begin{table}[tbp]
\centering
\small
\caption{Fully blind against partially aware solver on the 45 ITC2021 instances and on the 52
validation instances at equal budget.}
\label{tab:restart-h2h}
\setlength{\tabcolsep}{4pt}
\begin{tabular}{@{}lrrrrrrr@{}}
\toprule
 & & & & & \multicolumn{3}{c}{Feasibility} \\
\cmidrule(l){6-8}
Test & \shortstack{Wins\\fully blind} & Equal & \shortstack{Wins\\partially aware} & $p$-value & Only blind & Only aware & Neither \\
\midrule
\multicolumn{8}{@{}l}{\emph{45 ITC2021 instances, equal budget}} \\
Best, all runs & 28 & 2 & 11 & 0.009 & 1 & 0 & 3 \\
Best, 1~h & 33 & 1 & 5 & $<0.001$ & 1 & 1 & 4 \\
Best, 10~h & 29 & 2 & 10 & 0.003 & 1 & 0 & 3 \\
Best, 24~h & 26 & 2 & 13 & 0.05 & 0 & 0 & 4 \\
Average, 1~h & 31 & 1 & 7 & $<0.001$ & 1 & 1 & 4 \\
Average, 10~h & 31 & 1 & 9 & $<0.001$ & 1 & 0 & 3 \\
Average, 24~h & 26 & 1 & 14 & 0.08 & 0 & 0 & 4 \\
\midrule
\multicolumn{8}{@{}l}{\emph{52 validation instances}} \\
Best, 1~h & 35 & 2 & 5 & $<0.001$ & 0 & 0 & 10 \\
Average, 1~h & 33 & 2 & 7 & $<0.001$ & 0 & 0 & 10 \\
\bottomrule
\end{tabular}
\end{table}

\pgfplotstableread[col sep=comma]{figures/restart-ratio-equal.csv}\ratioequaldata
\begin{figure}[tbp]
\centering
\begin{tikzpicture}
\begin{axis}[
  width=0.78\textwidth, height=6.4cm,
  ymode=log, log ticks with fixed point,
  ymin=0.38, ymax=3.3, ytick={0.5,0.67,1,1.5,2,3},
  yticklabels={0.5,0.67,1,1.5,2,3},
  xmin=0, xmax=42, xtick={1,10,20,30,41},
  xlabel={Instances, sorted by ratio},
  ylabel={Fully blind / partially aware},
  label style={font=\footnotesize}, tick label style={font=\footnotesize},
  axis x line*=bottom, axis y line*=left, tick align=outside,
  extra y ticks={1}, extra y tick labels={}, extra y tick style={grid=major, grid style={black!50}},
]
\addplot[only marks, mark=*, mark size=1.4pt, blue!55!black]
  table[x=rank, y=ratio] {\ratioequaldata};
\end{axis}
\end{tikzpicture}
\caption{Ratio between the best values of the fully blind against partially aware solvers at equal
budget on a logarithmic scale. Below 1 the fully blind solver is better.}
\label{fig:restart-ratio}
\end{figure}
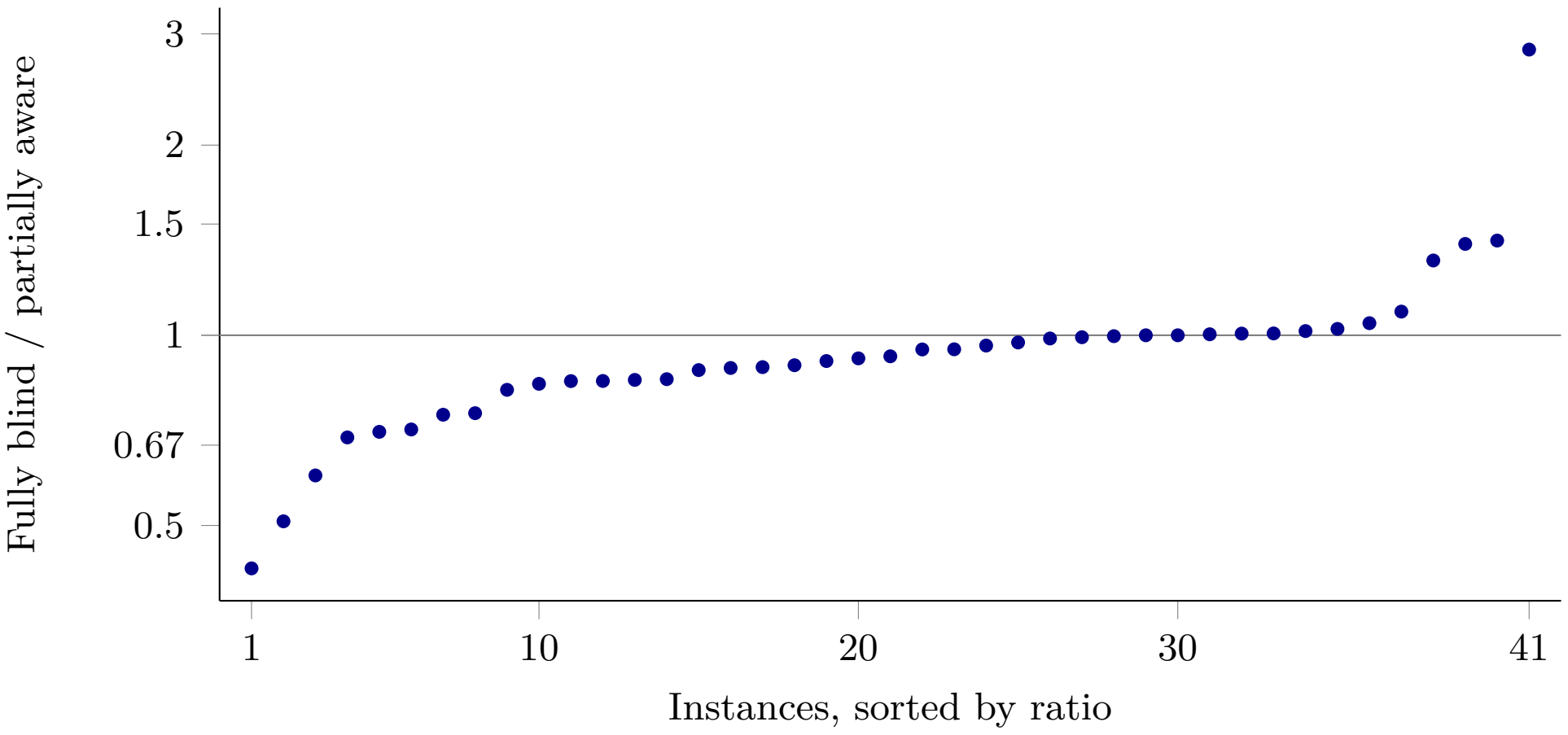

\begin{table}[tbp]
\centering
\small
\caption{Values per instance of the two solvers on the 45 ITC2021 instances and comparison with best
values at the end of the competition (2021) and the all-time bests. Underlined: the better of the
two solvers; in bold: a new all-time best; a dash: no feasible run.}
\label{tab:per-instance}
\begin{tabular}[t]{l rr rr}
\toprule
 & \multicolumn{2}{c}{Best values} & \multicolumn{2}{c}{Best of 24~h} \\
\cmidrule(lr){2-3}\cmidrule(lr){4-5}
Instance & 2021 & All-time & \shortstack{Fully\\blind} & \shortstack{Partially\\aware} \\
\midrule
Early 1 & 362 & 350 & \underline{392} & 460 \\
Early 2 & 160 & 144 & 287 & \underline{285} \\
Early 3 & 1012 & 934 & 1055 & \underline{1023} \\
Early 4 & 512 & 430 & \underline{697} & 735 \\
Early 5 & 3127 & 3127 & -- & -- \\
Early 6 & 3352 & 3287 & \underline{3833} & 3935 \\
Early 7 & 4763 & 4744 & \underline{4828} & 5681 \\
Early 8 & 1064 & 1051 & \underline{\textbf{1009}} & 1231 \\
Early 9 & 108 & 56 & \underline{121} & 283 \\
Early 10 & 3400 & 3400 & 4078 & \underline{3741} \\
Early 11 & 4436 & 4381 & \underline{4381} & 5175 \\
Early 12 & 380 & 315 & 880 & \underline{670} \\
Early 13 & 121 & 121 & \underline{165} & 195 \\
Early 14 & 4 & 4 & \underline{65} & 87 \\
Early 15 & 3368 & 2955 & \underline{3605} & 3892 \\
\midrule
Middle 1 & 5177 & 5177 & -- & -- \\
Middle 2 & 7381 & 7115 & -- & -- \\
Middle 3 & 9701 & 8648 & 9984 & \underline{9709} \\
Middle 4 & 7 & 7 & \underline{8} & \underline{8} \\
Middle 5 & 413 & 279 & 478 & \underline{450} \\
Middle 6 & 1125 & 1090 & 1655 & \underline{1650} \\
Middle 7 & 1784 & 1780 & \underline{2134} & 2247 \\
Middle 8 & 129 & 129 & \underline{\textbf{102}} & 148 \\
\bottomrule
\end{tabular}
\hfill
\begin{tabular}[t]{l rr rr}
\toprule
 & \multicolumn{2}{c}{Best values} & \multicolumn{2}{c}{Best of 24~h} \\
\cmidrule(lr){2-3}\cmidrule(lr){4-5}
Instance & 2021 & All-time & \shortstack{Fully\\blind} & \shortstack{Partially\\aware} \\
\midrule
Middle 9 & 450 & 415 & \underline{525} & 745 \\
Middle 10 & 1250 & 1228 & \underline{1248} & 1667 \\
Middle 11 & 2511 & 2177 & 2713 & \underline{2703} \\
Middle 12 & 911 & 597 & 1299 & \underline{449} \\
Middle 13 & 253 & 211 & \underline{233} & 459 \\
Middle 14 & 1172 & 1140 & \underline{1185} & 1289 \\
Middle 15 & 495 & 462 & 894 & \underline{647} \\
\midrule
Late 1 & 1969 & 1919 & \underline{2071} & 2119 \\
Late 2 & 5400 & 5379 & \underline{5603} & 5669 \\
Late 3 & 2369 & 2369 & 2574 & \underline{2463} \\
Late 4 & 0 & 0 & \underline{0} & \underline{0} \\
Late 5 & 1939 & 1849 & -- & -- \\
Late 6 & 923 & 872 & \underline{878} & 952 \\
Late 7 & 1558 & 1558 & \underline{1812} & 2057 \\
Late 8 & 934 & 934 & \underline{941} & 1060 \\
Late 9 & 563 & 498 & \underline{698} & 833 \\
Late 10 & 1988 & 1786 & 2249 & \underline{2195} \\
Late 11 & 207 & 196 & 286 & \underline{205} \\
Late 12 & 3689 & 3226 & \underline{3878} & 4439 \\
Late 13 & 1820 & 1813 & \underline{\textbf{1728}} & 1898 \\
Late 14 & 1206 & 1140 & \underline{1210} & 1359 \\
Late 15 & 20 & 0 & \underline{60} & 100 \\
 & & & & \\
\bottomrule
\end{tabular}

\end{table}

\begin{figure}[tbp]
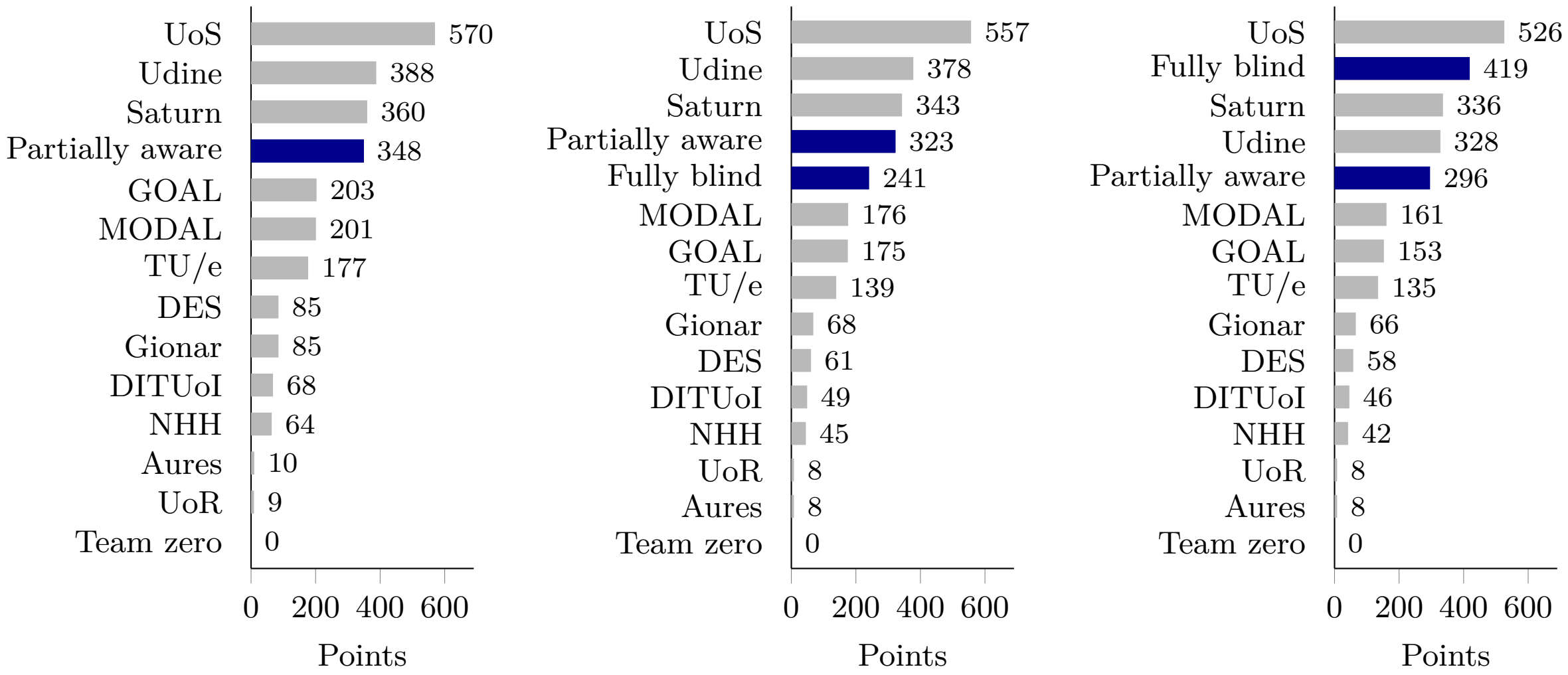

\centering
\begin{minipage}[t]{0.33\linewidth}
\centering
\rankingbars[0.42\linewidth]{figures/official-ranking-aware.csv}{14}\\[2pt]
{\small (a) Only partially aware}
\end{minipage}\hfill
\begin{minipage}[t]{0.33\linewidth}
\centering
\rankingbars[0.42\linewidth]{figures/official-ranking-both.csv}{15}\\[2pt]
{\small (b) Delivered solutions}
\end{minipage}\hfill
\begin{minipage}[t]{0.33\linewidth}
\centering
\rankingbars[0.42\linewidth]{figures/official-ranking-both-equal.csv}{15}\\[2pt]
{\small (c) Equal budget}
\end{minipage}
\caption{Ranking of ITC2021 with our solvers. (a)~The partially aware solver alone. (b)~Both
solvers with their delivered solutions. (c)~Both solvers at equal budget.}
\label{fig:official-both}
\end{figure}

The partially aware solver alone would be fourth with 348 points (Table~\ref{tab:budget} of the
supplementary material). In the
ranking of the competition with both solvers added, the order depends on the budget
(Figure~\ref{fig:official-both} and Table~\ref{tab:official}). With all the runs of the partially
aware solver and the delivered solutions of the fully blind one, the partially aware solver would be
fourth with 323 points, 20 behind Saturn (343), and the fully blind one fifth with 241. At equal
budget, the order is reversed: the fully blind solver would be second with 419 points, behind UoS
(526), and the partially aware one fifth with 296, behind Saturn (336) and Udine (328).

\begin{table}[tbp]
\centering
\footnotesize
\setlength{\tabcolsep}{2.8pt}
\caption{Ranking of ITC2021 with the fully blind solver, with the partially aware solver and with both added.}
\label{tab:official}
\begin{tabular}{@{}lrrrrrrrrrrrr@{}}
\toprule
 & & & \multicolumn{6}{c}{Fully blind with base budget} & \multicolumn{4}{c}{Fully blind with extended budget} \\
\cmidrule(lr){4-9}\cmidrule(l){10-13}
 & \multicolumn{2}{c}{13 teams} & \multicolumn{2}{c}{\shortstack{Only\\fully blind}} & \multicolumn{2}{c}{\shortstack{Only\\partially aware}} & \multicolumn{2}{c}{With both} & \multicolumn{2}{c}{\shortstack{Only\\fully blind}} & \multicolumn{2}{c}{With both} \\
\cmidrule(lr){2-3}\cmidrule(lr){4-5}\cmidrule(lr){6-7}\cmidrule(lr){8-9}\cmidrule(lr){10-11}\cmidrule(l){12-13}
Team & Place & Points & Place & Points & Place & Points & Place & Points & Place & Points & Place & Points \\
\midrule
UoS & 1 & 596 & 1 & 582 & 1 & 570 & 1 & 557 & 1 & 548 & 1 & 526 \\
Udine & 2 & 424 & 2 & 414 & 2 & 388 & 2 & 378 & 4 & 358 & 4 & 328 \\
Saturn & 3 & 386 & 3 & 365 & 3 & 360 & 3 & 343 & 3 & 358 & 3 & 336 \\
\textbf{Partially aware} & -- & -- & -- & -- & 4 & 348 & 4 & 323 & -- & -- & 5 & 296 \\
\textbf{Fully blind} & -- & -- & 4 & 277 & -- & -- & 5 & 241 & 2 & 443 & 2 & 419 \\
GOAL & 4 & 243 & 5 & 210 & 5 & 203 & 7 & 175 & 6 & 187 & 7 & 153 \\
MODAL & 5 & 236 & 6 & 204 & 6 & 201 & 6 & 176 & 5 & 189 & 6 & 161 \\
TU/e & 6 & 224 & 7 & 183 & 7 & 177 & 8 & 139 & 7 & 177 & 8 & 135 \\
DES & 7 & 122 & 8 & 89 & 8 & 85 & 10 & 61 & 8 & 86 & 10 & 58 \\
Gionar & 8 & 109 & 9 & 88 & 9 & 85 & 9 & 68 & 9 & 85 & 9 & 66 \\
DITUoI & 9 & 101 & 10 & 69 & 10 & 68 & 11 & 49 & 10 & 65 & 11 & 46 \\
NHH & 10 & 88 & 11 & 65 & 11 & 64 & 12 & 45 & 11 & 62 & 12 & 42 \\
Aures & 11 & 13 & 12 & 11 & 12 & 10 & 14 & 8 & 12 & 10 & 14 & 8 \\
UoR & 12 & 10 & 13 & 9 & 13 & 9 & 13 & 8 & 13 & 9 & 13 & 8 \\
Team zero & 13 & 5 & 14 & 0 & 14 & 0 & 15 & 0 & 14 & 0 & 15 & 0 \\
\bottomrule
\end{tabular}
\end{table}

\subsubsection{The 52 validation instances}
\label{sec:info-test}

We compared the two solvers on the 52 additional validation instances, as labeled by
\citet{vanbulck2024which} in their study, on ten runs of one hour per instance with 8 logical CPUs.
Neither agent had seen or used these instances before. Both solvers
find a feasible timetable for the same 42 instances, with 403 and 401 feasible runs out of 520,
respectively. Both solve instance Additional~16, which none of the eight solvers of the 2024 study
had solved. On these 42 instances, the best value of the fully blind
solver is lower than that of the partially aware one on 35 and higher on 5, with 2 ties, and its
average over the feasible runs is lower on 33 and higher on 7 (Table~\ref{tab:restart-h2h}). The
results are statistically significant. Hence, with the same runs and on instances that
neither solver had seen, the two solvers are equal on feasibility and the fully blind one is better
on the objective.

\subsubsection{The instances unsolved in 2024}
\label{sec:res-unsolved}

The partially aware solver was run on the whole dataset of the 2024 study, not only on the training
instances that it could use for development, including the 55
instances that none of the eight solvers of that study had solved. The partially aware solver
solves 12 of them: 11 from the 2024 dataset and the competition instance Early~10. Ten of the
twelve are training instances, on which the solver was developed. The fully blind solver also finds
a feasible solution for both of those it could access: Additional~16, among the validation
instances, and Early~10 from the competition.

Figure~\ref{fig:feas2024} compares the instances solved by the partially aware solver, in at least
one of ten repetitions of one hour, with those solved by the eight solvers of the 2024 study and by
their virtual best (VB), which combines the best solutions of the eight solvers. The partially aware
solver would rank second, behind Udine.

\pgfplotstableread[col sep=comma]{figures/feasibility-2024.csv}\feasdata
\pgfplotsset{
  feasbars/.style={
    width=\linewidth, height=5.6cm,
    ybar, bar width=8pt, bar shift=0pt,
    ymin=40, ymax=100, ytick={40,50,...,100},
    xmin=-0.7, xmax=9.7, xtick={0,...,9},
    xticklabels from table={\feasdata}{label},
    x tick label style={rotate=90, anchor=east, font=\footnotesize},
    y tick label style={font=\footnotesize},
    ylabel={Feasible instances (\%)}, ylabel style={font=\footnotesize},
    axis x line*=bottom, axis y line*=left, tick align=outside,
    nodes near coords, point meta=explicit,
    every node near coord/.append style={font=\scriptsize},
  },
  feas2024/.style={fill=gray!55, draw=none},
  feasvb/.style={fill=gray!25, draw=none},
  feasours/.style={fill=blue!55!black, draw=none},
}
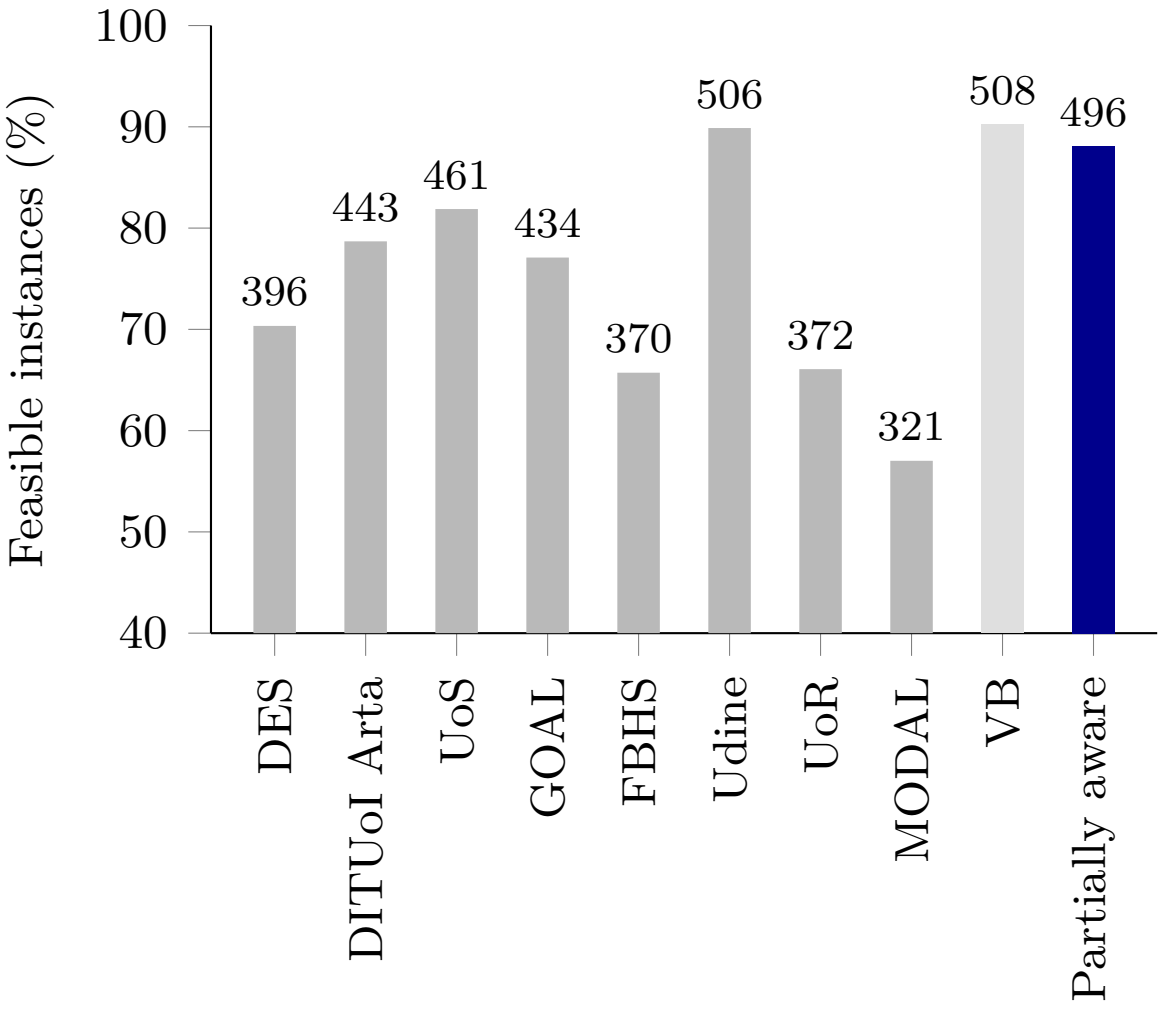
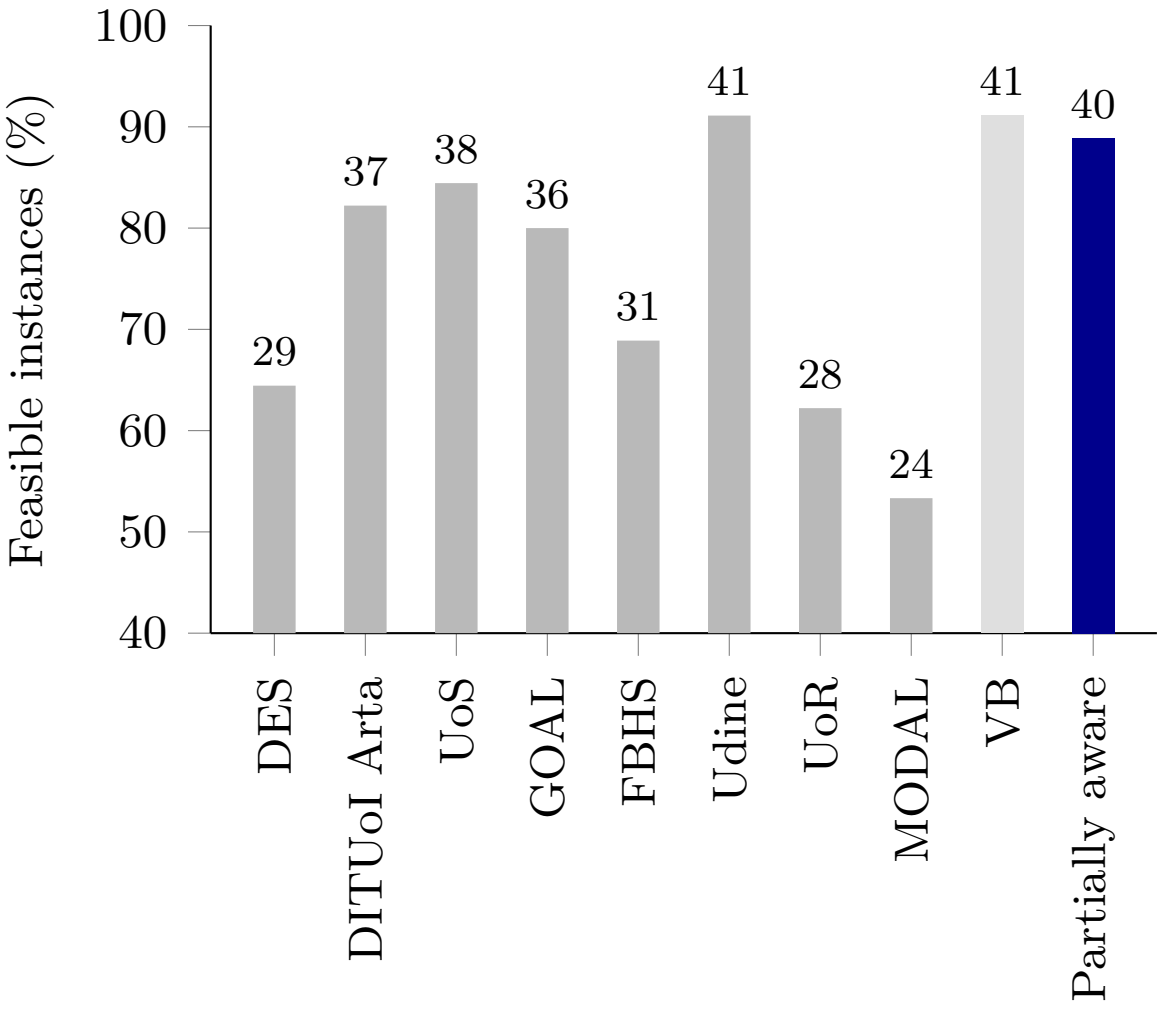
\begin{figure}[t]
\centering
\begin{subfigure}[b]{0.49\textwidth}
\centering
\begin{tikzpicture}
\begin{axis}[feasbars]
\addplot[feas2024] table[x expr=\coordindex, y=allpct, meta=all,
  restrict expr to domain={\thisrow{kind}}{0:0}] {\feasdata};
\addplot[feasvb] table[x expr=\coordindex, y=allpct, meta=all,
  restrict expr to domain={\thisrow{kind}}{1:1}] {\feasdata};
\addplot[feasours] table[x expr=\coordindex, y=allpct, meta=all,
  restrict expr to domain={\thisrow{kind}}{2:2}] {\feasdata};
\end{axis}
\end{tikzpicture}
\caption{All 563 instances}
\end{subfigure}\hfill
\begin{subfigure}[b]{0.49\textwidth}
\centering
\begin{tikzpicture}
\begin{axis}[feasbars]
\addplot[feas2024] table[x expr=\coordindex, y=itcpct, meta=itc,
  restrict expr to domain={\thisrow{kind}}{0:0}] {\feasdata};
\addplot[feasvb] table[x expr=\coordindex, y=itcpct, meta=itc,
  restrict expr to domain={\thisrow{kind}}{1:1}] {\feasdata};
\addplot[feasours] table[x expr=\coordindex, y=itcpct, meta=itc,
  restrict expr to domain={\thisrow{kind}}{2:2}] {\feasdata};
\end{axis}
\end{tikzpicture}
\caption{The 45 ITC2021 instances}
\end{subfigure}
\caption{Share of instances with a feasible timetable. (a)~All 518 additional and 45 ITC2021
instances. (b)~Only the 45 ITC2021 instances.}
\label{fig:feas2024}
\end{figure}

\subsection{Cost and environmental impact}
\label{sec:res-cost}

\begin{figure}[!t]
\centering
\begin{tikzpicture}[font=\footnotesize]
\definecolor{tku0}{HTML}{2A78D6}
\definecolor{tku1}{HTML}{EB6834}
\definecolor{tku2}{HTML}{1BAF7A}
\definecolor{tku3}{HTML}{EDA100}
\definecolor{tku4}{HTML}{E87BA4}
\definecolor{tku5}{HTML}{008300}
\definecolor{tku6}{HTML}{E34948}
\node[font=\small] at (0.00,2.20) {Fully blind, tokens: 275 million};
\fill[tku0, draw=white, line width=1pt] (0.00,0.00) -- ++(90.00:1.45) arc[start angle=90.00, end angle=55.96, radius=1.45] -- cycle;
\node at (0.52,1.71) {9\%};
\fill[tku1, draw=white, line width=1pt] (0.00,0.00) -- ++(55.96:1.45) arc[start angle=55.96, end angle=23.16, radius=1.45] -- cycle;
\node at (1.38,1.14) {9\%};
\fill[tku2, draw=white, line width=1pt] (0.00,0.00) -- ++(23.16:1.45) arc[start angle=23.16, end angle=-36.85, radius=1.45] -- cycle;
\node at (1.78,-0.21) {17\%};
\fill[tku3, draw=white, line width=1pt] (0.00,0.00) -- ++(-36.85:1.45) arc[start angle=-36.85, end angle=-128.51, radius=1.45] -- cycle;
\node at (0.23,-1.78) {25\%};
\fill[tku4, draw=white, line width=1pt] (0.00,0.00) -- ++(-128.51:1.45) arc[start angle=-128.51, end angle=-201.91, radius=1.45] -- cycle;
\node at (-1.73,-0.46) {20\%};
\fill[tku5, draw=white, line width=1pt] (0.00,0.00) -- ++(-201.91:1.45) arc[start angle=-201.91, end angle=-209.35, radius=1.45] -- cycle;
\node at (-1.61,0.77) {2\%};
\fill[tku6, draw=white, line width=1pt] (0.00,0.00) -- ++(-209.35:1.45) arc[start angle=-209.35, end angle=-270.00, radius=1.45] -- cycle;
\node at (-0.90,1.55) {17\%};
\node[font=\small] at (6.60,2.20) {Fully blind, estimated energy: 15~kWh};
\fill[tku0, draw=white, line width=1pt] (6.60,0.00) -- ++(90.00:1.45) arc[start angle=90.00, end angle=57.01, radius=1.45] -- cycle;
\node at (7.11,1.72) {9\%};
\fill[tku1, draw=white, line width=1pt] (6.60,0.00) -- ++(57.01:1.45) arc[start angle=57.01, end angle=14.35, radius=1.45] -- cycle;
\node at (8.05,1.04) {12\%};
\fill[tku2, draw=white, line width=1pt] (6.60,0.00) -- ++(14.35:1.45) arc[start angle=14.35, end angle=-43.78, radius=1.45] -- cycle;
\node at (8.33,-0.45) {16\%};
\fill[tku3, draw=white, line width=1pt] (6.60,0.00) -- ++(-43.78:1.45) arc[start angle=-43.78, end angle=-127.79, radius=1.45] -- cycle;
\node at (6.73,-1.79) {23\%};
\fill[tku4, draw=white, line width=1pt] (6.60,0.00) -- ++(-127.79:1.45) arc[start angle=-127.79, end angle=-203.36, radius=1.45] -- cycle;
\node at (4.87,-0.45) {21\%};
\fill[tku5, draw=white, line width=1pt] (6.60,0.00) -- ++(-203.36:1.45) arc[start angle=-203.36, end angle=-210.69, radius=1.45] -- cycle;
\node at (5.01,0.81) {2\%};
\fill[tku6, draw=white, line width=1pt] (6.60,0.00) -- ++(-210.69:1.45) arc[start angle=-210.69, end angle=-270.00, radius=1.45] -- cycle;
\node at (5.71,1.56) {16\%};
\node[font=\small] at (0.00,-2.70) {Partially aware, tokens: 922 million};
\fill[tku0, draw=white, line width=1pt] (0.00,-4.90) -- ++(90.00:1.45) arc[start angle=90.00, end angle=38.46, radius=1.45] -- cycle;
\node at (0.78,-3.29) {14\%};
\fill[tku1, draw=white, line width=1pt] (0.00,-4.90) -- ++(38.46:1.45) arc[start angle=38.46, end angle=-9.73, radius=1.45] -- cycle;
\node at (1.73,-4.46) {13\%};
\fill[tku2, draw=white, line width=1pt] (0.00,-4.90) -- ++(-9.73:1.45) arc[start angle=-9.73, end angle=-95.94, radius=1.45] -- cycle;
\node at (1.08,-6.33) {24\%};
\fill[tku3, draw=white, line width=1pt] (0.00,-4.90) -- ++(-95.94:1.45) arc[start angle=-95.94, end angle=-129.18, radius=1.45] -- cycle;
\node at (-0.69,-6.55) {9\%};
\fill[tku4, draw=white, line width=1pt] (0.00,-4.90) -- ++(-129.18:1.45) arc[start angle=-129.18, end angle=-177.76, radius=1.45] -- cycle;
\node at (-1.60,-5.70) {13\%};
\fill[tku5, draw=white, line width=1pt] (0.00,-4.90) -- ++(-177.76:1.45) arc[start angle=-177.76, end angle=-196.02, radius=1.45] -- cycle;
\node at (-1.78,-4.69) {5\%};
\fill[tku6, draw=white, line width=1pt] (0.00,-4.90) -- ++(-196.02:1.45) arc[start angle=-196.02, end angle=-270.00, radius=1.45] -- cycle;
\node at (-1.08,-3.47) {21\%};
\node[font=\small] at (6.60,-2.70) {Partially aware, estimated energy: 54~kWh};
\fill[tku0, draw=white, line width=1pt] (6.60,-4.90) -- ++(90.00:1.45) arc[start angle=90.00, end angle=37.91, radius=1.45] -- cycle;
\node at (7.39,-3.29) {14\%};
\fill[tku1, draw=white, line width=1pt] (6.60,-4.90) -- ++(37.91:1.45) arc[start angle=37.91, end angle=-17.10, radius=1.45] -- cycle;
\node at (8.36,-4.58) {15\%};
\fill[tku2, draw=white, line width=1pt] (6.60,-4.90) -- ++(-17.10:1.45) arc[start angle=-17.10, end angle=-106.84, radius=1.45] -- cycle;
\node at (7.44,-6.48) {25\%};
\fill[tku3, draw=white, line width=1pt] (6.60,-4.90) -- ++(-106.84:1.45) arc[start angle=-106.84, end angle=-136.57, radius=1.45] -- cycle;
\node at (5.66,-6.42) {8\%};
\fill[tku4, draw=white, line width=1pt] (6.60,-4.90) -- ++(-136.57:1.45) arc[start angle=-136.57, end angle=-183.77, radius=1.45] -- cycle;
\node at (4.92,-5.51) {13\%};
\fill[tku5, draw=white, line width=1pt] (6.60,-4.90) -- ++(-183.77:1.45) arc[start angle=-183.77, end angle=-199.90, radius=1.45] -- cycle;
\node at (4.85,-4.53) {4\%};
\fill[tku6, draw=white, line width=1pt] (6.60,-4.90) -- ++(-199.90:1.45) arc[start angle=-199.90, end angle=-270.00, radius=1.45] -- cycle;
\node at (5.57,-3.43) {19\%};
\fill[tku0] (-1.90,-7.32) rectangle ++(0.24,0.24);
\node[anchor=west] at (-1.60,-7.20) {Prompts and interaction with the researcher};
\fill[tku1] (-1.90,-7.78) rectangle ++(0.24,0.24);
\node[anchor=west] at (-1.60,-7.66) {Coordination between sessions};
\fill[tku2] (-1.90,-8.24) rectangle ++(0.24,0.24);
\node[anchor=west] at (-1.60,-8.12) {Analysis (literature, plans, results)};
\fill[tku3] (-1.90,-8.70) rectangle ++(0.24,0.24);
\node[anchor=west] at (-1.60,-8.58) {Solver development};
\fill[tku4] (5.30,-7.32) rectangle ++(0.24,0.24);
\node[anchor=west] at (5.60,-7.20) {Experiment management};
\fill[tku5] (5.30,-7.78) rectangle ++(0.24,0.24);
\node[anchor=west] at (5.60,-7.66) {Verification and validation};
\fill[tku6] (5.30,-8.24) rectangle ++(0.24,0.24);
\node[anchor=west] at (5.60,-8.12) {Diary, prompts and version control};
\end{tikzpicture}
\caption{Tokens and estimated server energy of the agent's model calls by activity.}
\label{fig:tokens}
\end{figure}
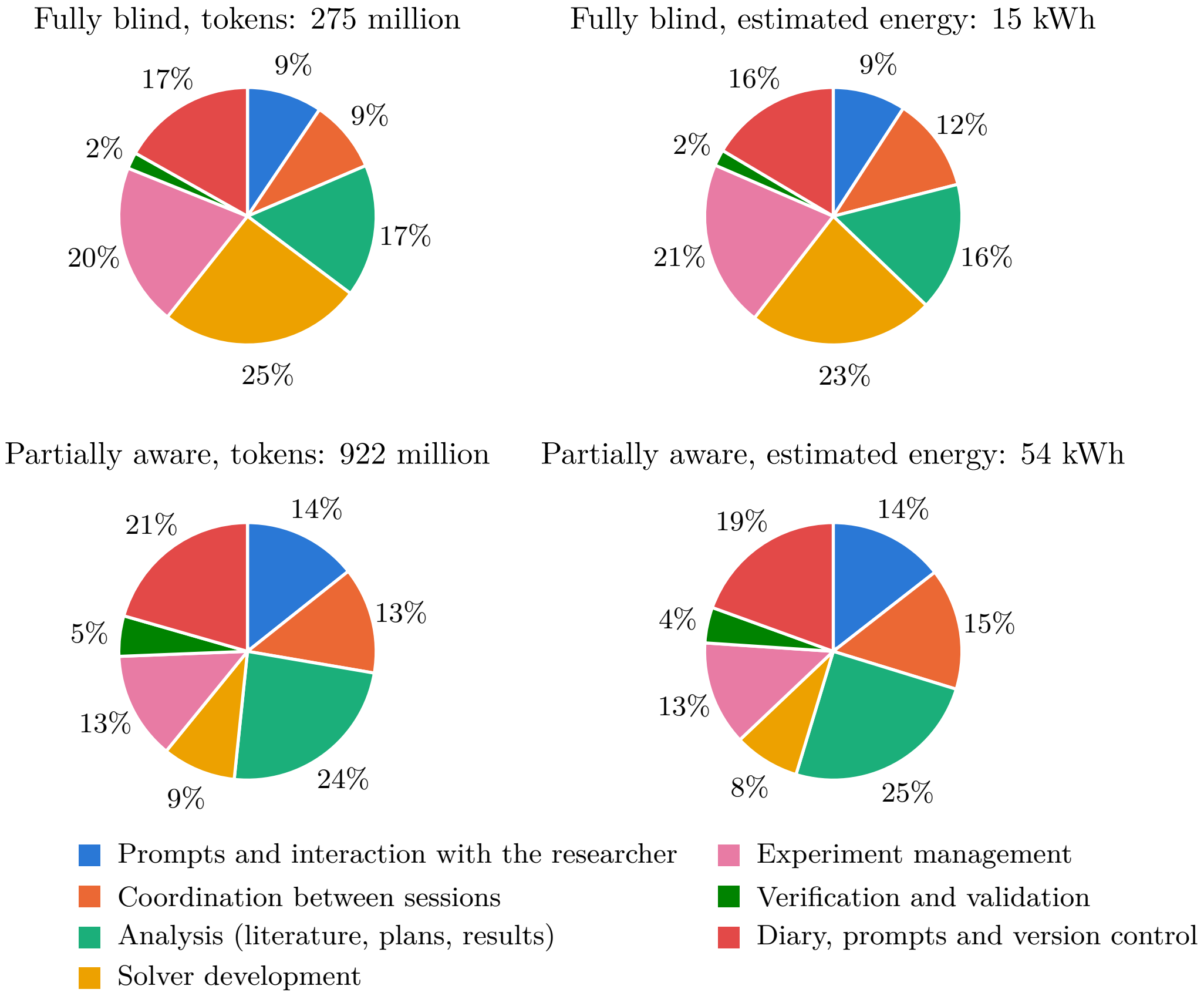

We now turn to the fourth research question: the cost of the two experiments, in terms of money and
energy consumption. In the fully blind
experiment, the agent worked from 7 to 11~November 2026, in ten sessions. These ten sessions
processed 275 million tokens. At the list prices of
\modelname{} in the Claude API \citep{anthropic2026pricing}, these tokens are worth 110~EUR. In the
partially aware experiment, the agent worked from 19~October to 7~November 2026, in a total of 13
sessions. These 13 sessions processed 922 million tokens, worth 404~EUR
(Table~\ref{tab:token-types}).
 Hence, the fully blind experiment cost about a quarter of the
partially aware one. A session stays open for days between messages, even when inactive, so
we do not report durations. The prices are converted from US dollars at the exchange rate of early
November 2026. To assess the environmental impact of this development, we turn the tokens into
energy consumption. The energy per token of Claude models is not public, so the conversion was made
by Claude itself from public estimates for other models, and the result must be taken with
caution. Inference took about 15~kWh of server electricity in the fully blind experiment and about
54~kWh in the partially aware one. These figures give only an order of magnitude, and
they leave out the data center, the network, the training of the model and the computation on the
cluster. Figure~\ref{fig:tokens} splits the tokens and the estimated energy of the two experiments
by activity. Each model call is assigned an activity from the tools that it called and the files
and commands that it touched, with the same rules for the two experiments. In the fully blind
experiment, the development of the solver takes 25\% of the tokens, experiment management 20\%,
the diary, the prompt records and version control 17\%, the analysis of the literature, of plans
and of results 17\%, the interaction with us 9\%, the coordination between sessions 9\% and
verification 2\%. In the partially aware experiment, the analysis takes 24\%, the diary, the prompt
records and version control 21\%, the interaction with us 14\%, experiment management 13\%, the
coordination 13\%, the development of the solver only 9\% and verification 5\%. The fully blind
agent spent a larger share of its work on the solver. Thus, the fully blind agent used about
70 million tokens for solver development and the partially aware one about 85 million. We remark
that the split is a heuristic, and it has a certain degree of uncertainty. The figure also shows the
split for the energy in kWh.

\begin{table}[tbp]
\centering
\small
\caption{Tokens used by type, the list prices per million tokens, and total cost and estimated
energy.}
\label{tab:token-types}
\begin{tabular}{@{}lrrr@{}}
\toprule
Tokens & Fully blind & Partially aware & EUR per million \\
\midrule
Input & 54\,709 & 437\,150 & 3.57 \\
Cache write & 6\,091\,880 & 25\,824\,612 & 4.46 or 7.14 \\
Cache read & 267\,576\,451 & 892\,375\,579 & 0.18 \\
Output & 1\,038\,121 & 3\,513\,283 & 17.86 \\
\midrule
Total & 274\,761\,161 & 922\,150\,624 & \\
Total cost (EUR) & 110 & 404 & \\
Estimated energy (kWh) & 15 & 54 & \\
\bottomrule
\end{tabular}

\end{table}

\section{Discussion}
\label{sec:discussion}

In this section, we answer and discuss the four research questions.

\subsection{How far can an LLM coding agent go?}
\label{sec:rq1}

The first question asks how far an LLM coding agent with limited supervision can go under the
conditions of the participants in ITC2021. The fully blind agent delivered a working solver after less
than two days of elapsed time, with no code and no technical suggestion from us. With the
computational budget that its agent chose, the solver finds a feasible timetable for 40 of the 45
instances and would be fourth in the competition, out of fourteen teams; with an extended budget, it
would be second. Hence, the agent reached the level of the best participants of the competition,
although not the first place. The experiment was performed only once per setting, so it does not
tell us about other attempts. However, the competition lasted six months, while the development took
place in a few days. We can therefore answer that an LLM would be capable of reaching the podium of
the competition under certain conditions. Therefore, the answer to
the title of the paper is ``almost''.

\subsection{What changes with more information?}
\label{sec:info}

The second question asks what the value of previously known information is. With equal
computational budget, the fully blind solver is as good as the partially aware one on feasibility
and better on the objective. Thus, the solver built with more information was not better.

A key difference comes from decisions in algorithm design: the local search of the partially aware
solver cannot change the pairings of its initial timetable with 18 and 20 teams, whereas the fully
blind solver changes the pairings with PartialSwapTeams and its phased variant. The agent of the
partially aware experiment had written PartialSwapTeams on day~3, but it abandoned the move after
preliminary experiments. We advised the partially aware agent to find feasible timetables reliably, because on some
instances feasibility is hard, and on these instances a feasible timetable can earn many more points
than the other teams. The fully blind agent, which was only asked for the lowest penalty on the 45
instances, as in the competition, was not disadvantaged by the lack of this advice: it finds a
feasible timetable for 42 of the 52 validation instances, as many as the partially aware solver,
and for 42 of the 45 ITC2021 instances at equal budget, against 41. Our records are not enough to say
why one solver does better than the other; nevertheless, they give a clue, which is that other
factors might matter more than the access to more information.

\subsection{What kind of solver does the LLM design?}
\label{sec:rq3}

The third question asks what kind of solver the LLM designs, and whether it produces new ideas. The
two solvers do not contain new ideas. Both agents recombined, in a smart way, methods that were well
known before the competition: a simulated annealing with the classical neighborhoods of the traveling
tournament problem and dynamic weights on the hard constraints, a large neighborhood search with
CP-SAT, and a decomposition of the first-break-then-schedule family.
The only element of the fully blind solver that is not
standard, the phased variant of PartialSwapTeams, has a counterpart in the solver of
\citet{rosati2022mnsa}, and the model may have seen it in its training.
It is valuable to remark that
neither agent chose one of the so-called metaphor-based metaheuristics that appeared recently in
great number, whose claimed novelty has been questioned
\citep{sorensen2015metaphor,aranha2022metaphor},
and which often describe known search mechanisms in the vocabulary of animal behaviors or natural
phenomena.

\subsection{How much does it cost?}
\label{sec:rq4}

The fourth question asks how much it costs, in terms of money and energy consumption, to produce a
solver that reaches the podium of the competition. The tokens of the fully blind
experiment, from the first session to the day after the delivery and with the coordinator, are worth
110~EUR at list price, and their inference took an estimated 15~kWh of server electricity. To these
figures one has to add the computation for the runs, which however are required also when the
developer is human. Hence, for a non-expert who wants to take part in a competition like
ITC2021 with an LLM, the investment in the development is of the order of a hundred euros of
tokens, or a subscription, which often covers the cost. Investing four times as many tokens did not
produce a better solver.

\subsection{Errors of the agent}
\label{sec:process}
\label{sec:limits}

In the fully blind experiment, the diary records one error. After the tuning, the agent added the
results to its development branch while the same files were still untracked in the copy of the
repository on the cluster. Therefore, the update of that copy failed, and the launch of the final
runs was refused until we reported the message and the agent explained how to repair the copy. This
error changed no result. The diary also reports corrections that the agent made by itself after
measuring its own search: one on the local search neighborhoods and one on the dynamic weights. In
the partially aware experiment, of the six errors that could have changed a result, the agent found
five by itself, and fixed the sixth after we pasted the error message of the cluster.

\subsection{Threats to validity}
\label{sec:threats}

The main threat is that each of the two processes ran once, with one supervisor and one model,
resulting in two solvers. A second run from the same prompts could produce a
different solver, and we have not measured how different.
We do not know how much variability there is for a process that lasts days. Nevertheless, running
repeated experiments would have prevented a deep analysis of the design and composition of the two
solvers, and one experiment already tells enough about the main question of the paper.

The second threat concerns what the agent knew. During its training, the model may have seen the
papers that describe the ITC2021 solvers and the public code of some of them. Unfortunately, this
cannot be ruled out.
Indeed, Anthropic declares June 2026 as the knowledge cutoff of \modelname{}
\citep{anthropic2026cutoff}.
We have not asked the
model what it can say about the ITC2021 solvers and the best values of the instances. In the fully
blind experiment, the rules limit what the agent looked up, not what the model
may remember. We cannot discard, then, the recall of methods for the problem in general.

The third threat is our own position. The author of this paper is a co-author of
\citet{vanbulck2024which} and of one of the eight solvers of that study \citep{rosati2022mnsa},
aware of the results of the other solvers. However, we consider this factor negligible. The content of the starting repository does not contain
any of this information, and the diary records no technical suggestion on the solver.

Finally, our results come from runs made in 2026, although on processors of a generation released
in 2021. However, the competition set no time limit and the computation behind the solutions that
the teams submitted is not always known, so that our more modern machines likely played a minor
role.

\subsection{Implications of this study}
\label{sec:implications}

We see three implications of this study. First, if LLM coding agents can obtain results at least as good as those
of human experts, in a few days instead of months, optimization competitions have to be rethought.
Second, the threshold of access to the solution of hard combinatorial problems has dropped: even a
non-expert with basic knowledge could produce a competitive solver, with tokens worth about a
hundred euros. Third, regarding the developed methods, neither agent developed a unitary or
innovative method, but each solver is an assembly of different techniques. This agrees with the
study of \citet{lajci2026coding} on the healthcare timetabling competition, in which the agent
reached the level of the competition by refining a well-known method, without new ideas. New ideas, therefore,
still seem to come from humans.

\section{Conclusions and Future Work}
\label{sec:conclusions}

Two LLM coding agents designed, implemented and evaluated two solvers for the sports time\-tabling
problem of the ITC2021 competition under the conditions of the participants. The first agent, which
we called fully blind, received only the knowledge and the instances of the participants. A second
agent, which we called partially aware, could also read the literature that followed the
competition.

With its delivered solutions, the fully blind solver would be fourth in the official ranking of the
competition, and with additional budget, it would be second. The partially aware solver would be
fourth, and fifth, three positions behind the fully blind one, when both are inserted. The fully
blind solver is also superior on 52 validation instances that neither solver saw or used, and that
we kept for comparison.

The short answer to the question of the title is almost. With its delivered solutions, the fully
blind solver would not have reached the podium. With the extended budget, it would, instead, have reached the podium. Thus, it would have been
possible for a non-expert to use an LLM to design a podium-level solver for the ITC2021
competition.

Moreover, we found out that the solver built with more information was not better. The access to
more information seems to have provided no significant advantage to the partially aware solver and
the fully blind one,
which did not receive the advice on feasibility, was not disadvantaged by its lack.

Finally, the tokens of the fully blind experiment are worth 110~EUR at list price, and their
inference took an estimated 15~kWh of server electricity. Figures for the partially aware solver
are 404~EUR and 54~kWh.

For future work, we plan to define a benchmarking protocol for LLMs in optimization competitions,
for different degrees of human control and access to knowledge. Second, we need to understand how
much the models use information they have learned about a problem during their training, and how to
avoid it. Finally, we would like to repeat the study for more timetabling competitions, and possibly
with more repetitions per experiment.

\section*{CRediT authorship contribution statement}
Roberto Maria Rosati: Conceptualization, Methodology, Investigation, Validation, Resources,
Writing -- original draft, Writing -- review \& editing, Project administration.

\section*{Declaration of competing interest}
The author declares no known competing financial interests or personal relationships that could
have appeared to influence the work reported in this paper. As stated in
Section~\ref{sec:threats}, the author is a co-author of \citet{vanbulck2024which} and of one of the
solvers compared there \citep{rosati2022mnsa}.

\section*{Funding}
This research did not receive any specific grant from funding agencies in the public, commercial,
or not-for-profit sectors.

\section*{Data and code availability}
The code of the two solvers and the prompts are available in the repository
\url{https://doi.org/10.5281/zenodo.25310697}, together with the best solutions of the
two solvers on the 45 ITC2021 instances, on the 52 validation instances and on the instances
unsolved in 2024, with the values of the RobinX validator, and with the rules of the two
experiments. There, \nolinkurl{solvers/fully-blind} is the delivered code of the fully
blind solver, and \nolinkurl{solvers/partially-aware} that of the partially aware one. The instance files are those distributed by the
organizers of ITC2021 and by the authors of the 2024 study.

\section*{Declaration of generative AI and AI-assisted technologies in the manuscript preparation process}
The study concerns capabilities of the AI to design algorithms. The code was entirely written by an
AI coding agent, \modelname{} with reasoning effort \effortnote{}, as described in
Section~\ref{sec:design}. The experimental design has been partially written by the agent, as described in this manuscript. Tables
and plots of the manuscript have also been arranged by the agent and revised. The research
questions and research design were defined by the author, who also checked and approved all code, data and
results. The classification of the messages of the author in Table~\ref{tab:prompt-classes} of the
supplementary material was made by the same agent. After using this tool, the author reviewed and
edited the content as needed and takes full responsibility for the content of the published article.

\section*{Acknowledgements}
We thank David Van Bulck for sharing, on behalf of the organizers of ITC2021, the official results
of the competition.

\bibliographystyle{apacite}
\bibliography{refs}

\end{document}